\documentclass[
    11pt,
    a4paper,
    parskip=half,
    headings=normal
]{scrartcl}

\usepackage{booktabs}
\usepackage{adjustbox}
\usepackage{graphicx}
\usepackage[table]{xcolor}
\usepackage{array}

\usepackage{tikz}

\usepackage{fontawesome5}

\newcommand{\goldmedal}{\textcolor{yellow!70!orange}{\faMedal}}
\newcommand{\silvermedal}{\textcolor{gray}{\faMedal}}
\newcommand{\bronzemedal}{\textcolor{orange!70!brown}{\faMedal}}

\newcommand{\yes}{\textcolor{green!55!black}{\ensuremath{\checkmark}}}

\newcommand{\enhsptwentyfive}{ENHSP-25}

\newcommand{\enhspSOCS}{ENHSP-NM}

\newcommand{\pddltxt}[1]{\texttt{#1}}

\newcommand{\hmaxheuristic}{h^{\max}}
\newcommand{\hblindheuristic}{h^{\mathrm{blind}}}

\newcommand{\NumericTableSetup}{\centering
  \scriptsize
  \setlength{\tabcolsep}{3pt}\renewcommand{\arraystretch}{1.12}}

\newenvironment{NumericTableBox}{\begin{adjustbox}{max width=\textwidth,center}}{\end{adjustbox}}

\newcommand{\actionSet}{\mathit{Act}}

\tikzstyle{world} =[circle,    thick, draw=black,         fill=black, minimum size=5pt, inner sep=0pt]
\tikzstyle{dworld}=[circle,    thick, draw=black, double, fill=black, minimum size=5pt, inner sep=0pt]
\tikzstyle{event} =[rectangle, thick, draw=black,         fill=black, minimum size=5pt, inner sep=0pt, outer sep=2pt]
\tikzstyle{devent}=[rectangle, thick, draw=black, double, fill=black, minimum size=5pt, inner sep=0pt, outer sep=2pt]

\tikzstyle{graphicalworld} =[rectangle,         rounded corners, draw=black, thick, inner sep=6pt, outer sep=2pt]
\tikzstyle{graphicaldworld}=[rectangle, double, rounded corners, draw=black, thick, inner sep=6pt, outer sep=2pt]

\tikzstyle{block}=[rectangle, draw=black, thick, minimum size=20pt, outer sep=1pt]
\tikzstyle{wblock}=[rectangle, draw=white, thick, minimum size=20pt, outer sep=1pt]
\tikzstyle{stack}=[draw=white, minimum width=20pt]

\usepackage{listings}

\definecolor{backcolour}{HTML}{F6F6F6}
\definecolor{codegreen}{HTML}{008000}

\lstdefinelanguage{EPDDL} {
    sensitive=true,           morecomment=[l]{;},       alsoletter={:,-,.,!,=,/},   backgroundcolor=\color{backcolour},
    commentstyle=\color{codegreen},
    basicstyle=\footnotesize\ttfamily,
    basewidth=0.6em,
    keywordstyle=\color{blue},
    morekeywords={
        define,domain,problem,action-type-library,basic,
        not,and,or,imply,iff,when,forall,exists,exists!,=,/=,in,either,
        :and,:forall,
        if,else-if,else,
        :domain,:requirements,:types,object,agent,world,event,:constants,
        :objects,:agents,:agent-groups,
        :predicates,:fact,:action-type-libraries,
        :event,:action,:action-type,:conditions,
        :propositional-precondition,:propositional-postconditions,:propositional-event,
        :trivial-precondition,:trivial-postconditions,:trivial-event,
        :non-trivial-precondition,:non-trivial-postconditions,:non-trivial-event,
        :parameters,:precondition,:effects,
        :events,:relations,:designated,
        :observability-types,:observability-conditions,
        :init,:facts,:facts-init,:worlds,:labels,
        :goal,
default,
        C.,Kw.,
        :agent-groups,
        :list-comprehensions,
        :common-knowledge,
        :modal-formulas,
        :conditional-effects,
        :modal-goals,
        :del,
        :modal-obs-conditions,
        :disjunctive-formulas,
        :modal-postconditions,
        :disjunctive-goals,
        :modal-preconditions,
        :disjunctive-list-formulas,
        :multi-pointed-models,
        :disjunctive-obs-conditions,
        :negative-formulas,
        :disjunctive-postconditions,
        :negative-goals,
        :disjunctive-preconditions,
        :negative-list-formulas,
        :equality,
        :negative-obs-conditions,
        :events-conditions,
        :negative-postconditions,
        :existential-formulas,
        :negative-preconditions,
        :existential-goals,
        :ontic-actions,
        :existential-list-formulas,
        :pal,
        :existential-obs-conditions,
        :partial-observability,
        :existential-postconditions,
        :quantified-formulas,
        :existential-preconditions,
        :quantified-goals,
        :finitary-S5-theories,
        :quantified-list-formulas,
        :facts,
        :quantified-obs-conditions,
        :general-formulas,
        :quantified-postconditions,
        :general-frames,
        :quantified-preconditions,
        :general-goals,
        :static-common-knowledge,
        :general-list-formulas,
        :typing,
        :general-obs-conditions,
        :universal-formulas,
        :general-postconditions,
        :universal-goals,
        :general-preconditions,
        :universal-list-formulas,
        :group-modalities,
        :universal-obs-conditions,
        :KD45-frames,
        :universal-postconditions,
        :knowing-whether,
        :universal-preconditions,
        :lists
    }
}

\usepackage[T1]{fontenc}
\usepackage{newtxtext}
\usepackage{newtxmath}

\usepackage{amsmath}
\usepackage{mathtools}
\usepackage{bm}

\usepackage{microtype}
\usepackage[all]{foreign}

\usepackage{graphicx}
\usepackage{booktabs}
\usepackage{multirow}
\usepackage{array}
\usepackage{subfig}
\usepackage{rotating}
\usepackage{adjustbox}

\usepackage{enumitem}
\usepackage{paralist}

\usepackage{tikz}

\usetikzlibrary{positioning,arrows}

\usepackage{pgfplots}

\usepackage{xcolor}
\usepackage[
    colorlinks=true,
    linkcolor=black,
    citecolor=black,
    urlcolor=blue
]{hyperref}
\usepackage[nameinlink,noabbrev]{cleveref}

\usepackage[authoryear]{natbib}
\let\cite\citep

\setkomafont{section}{\large\bfseries}
\setkomafont{subsection}{\normalsize\bfseries}
\setkomafont{title}{\LARGE\bfseries}
\setkomafont{author}{\normalsize}

\title{The 2026 International Planning Competition}

\author{
Luigi Bonassi\thanks{Oxford Robotics Institute, University of Oxford, United Kingdom}
\and
Alessandro Burigana\thanks{University of Rennes, France}
\and
Joan Espasa Arxer\thanks{School of Computer Science, University of St. Andrews, United Kingdom}
\and
Francesco Fabiano\thanks{Department of Computer Science, University of Oxford, United Kingdom}
\and
Francesco Percassi\thanks{School of Computing and Engineering, University of Huddersfield, Huddersfield, United Kingdom}
\and
Enrico Scala\thanks{Dipartimento di Ingegneria dell’Informazione, Università degli Studi di Brescia, Italy}
}

\date{November 2026}

\makeatletter
\begin{document}

\maketitle

\begin{abstract}
The International Planning Competition (IPC) is a series of competitions on automated planning, the problem of automatically deciding which actions an agent should take to achieve its goals. First held in 1998, the IPC has helped establish standard modelling languages, such as PDDL, and benchmark sets that are widely used by the research community. This paper presents an overview of the 2026 edition of the IPC, which included tracks on numeric and epistemic planning. The primary aim of these tracks is to evaluate state-of-the-art planning systems on common benchmark sets and to make the software, data, and experimental results produced by the competition available to the research community. Numeric planning deals with problems with mixed Boolean and numeric state variables. Numeric variables provide a natural way to represent quantitative constraints, limited resources, capacities, and distances, as well as changes to these quantities caused by actions. The numeric track included three subtracks and received 32 planners from ten participating teams. These planners were evaluated on 13 numeric planning domains.
Epistemic planning deals with multi-agent scenarios where each agent holds their own knowledge or beliefs, and where actions may change both the environment and the knowledge or beliefs of the agents. Problems were represented in EPDDL, a novel extension of PDDL for representing epistemic planning problems. The epistemic track was organised into Basic, Intermediate, and Hard levels of increasing expressivity. Four planners were evaluated in a satisficing setting on 100 instances drawn from 11 domains. This paper describes the formalisms, benchmark domains, participating planners, and evaluation procedures of both tracks and analyses the results obtained in the competition.
\end{abstract}

\section{Introduction}

Automated planning is a central area of Artificial Intelligence that deals with the problem of deciding which actions an agent should perform to achieve its goals~\cite{DBLP:books/daglib/0014222,russell2020artificial}. This problem becomes particularly relevant in complex environments, where many actions may be available, and decisions may require to reason about numeric constraints, limited resources, and the behaviour or information of other agents. Research in automated planning addresses two closely related questions: which models and languages are suitable for representing such planning problems, and how to construct effective planning systems, also called planners, for solving the problems expressed in those models.

The International Planning Competition (IPC) is a long-standing competition aimed at evaluating automated planning systems, first held in 1998~\cite{IPC98, LongFox2003, ipc2009, ipc2014, ipc2015, DBLP:journals/aim/ColesCOJLSY12,IPC2023}. In addition to planner evaluation, it provides, and in some cases standardises, common benchmark problems, modelling languages, and evaluation criteria under which different planning approaches can be compared. The competition is also a practical means of identifying which classes of problems current planners can handle reliably and where their limitations remain. Over the different editions, the IPC also has contributed to establishing benchmarks and useful software whose benefits go beyond the competition itself.

This paper presents an overview of the 2026 edition of the IPC (IPC-2026) and reports its results. IPC-2026 focuses on two tracks: numeric planning and epistemic planning. The numeric track considers problems in which the state of the environment is represented by a combination of Boolean and numeric state variables. Numeric variables provide a natural way to model quantities such as available resources, capacities, distances, and accumulated costs. These quantities may be tested or modified by actions and may constrain which actions can be executed. The epistemic track considers multi-agent problems in which
the state representation also captures what agents know or believe, as well as how their knowledge and beliefs change when actions are performed. The two tracks address different forms of planning and were organised separately, with
their own input languages, benchmark sets, participants, and evaluation procedures.

The numeric track first appeared as a standalone track at IPC-2023~\cite{IPC2023}, making IPC-2026 its second edition. This track adopts the same input language as the previous edition, that is, PDDL~2.1~\cite{FoxLong2003PDDL21}. In addition, it hosted three subtracks: (i) Agile, where the objective is to find any plan as fast as possible, (ii) Satisficing, which focuses on finding high-quality plans within a certain timeout, and (iii) Optimal, which requires finding optimal solutions within the time limit. In total, ten teams participated in the numeric track and submitted a total of 32 planners. These planners were evaluated on 13 domains, seven of which were newly designed for this competition.

The IPC-2026 hosted the first epistemic planning track. Problems of this track are specified in EPDDL, a language that was recently developed to provide a common representation of epistemic planning domains and problems~\cite{burigana2026epistemic}, and whose semantics is based on Dynamic Epistemic Logic~\cite{book/springer/vanDitmarsch2007}. This track consists of a single satisficing track divided into Basic, Intermediate, and Hard levels. These levels describe increasing expressive requirements rather than simply increasing instance sizes. The Basic level covers knowledge and public or semi-private information change. The Intermediate level additionally permits belief, common knowledge or belief, private actions, and oblivious agents. The Hard level allows less restricted epistemic states and actions, including non-deterministic outcomes and deceptive observability patterns. Four planners were evaluated on 100 instances drawn from 11 domains spanning these three levels.

The following sections provide a detailed description of the epistemic and numeric tracks. For each track, we introduce the underlying planning formalism and input language, the participating planners, the subtracks or expressivity levels, the benchmark domains, and the competition results.

\section{Epistemic Planning Track}
    In this section, we report on the Epistemic Track of the International Planning Competition.
    We begin by introducing epistemic planning tasks (\Cref{sec:ep-bg}), which constitute the computational tasks targeted by the planners participating in this track, together with the EPDDL language used to specify epistemic planning tasks.
    We then describe the three expressivity levels of the track (\Cref{sec:ep-subtracks}), the planners participating in the competition (\Cref{sec:ep-part}), and the benchmark domains used for their evaluation (\Cref{sec:ep-domains}).
    Finally, we present and analyse the competition results (\Cref{sec:ep-res}), and discuss the main conclusions of the track (\Cref{sec:ep-concl}).
    
    \subsection{Background}\label{sec:ep-bg}
    Epistemic planning is an enrichment of classical planning with the notions of knowledge/belief.
    One of the most well-known and adopted semantics for epistemic planning is based on \emph{Dynamic Epistemic Logic} (DEL)~\cite{book/springer/vanDitmarsch2007}.
    The competition considered a slight variation of this framework called \emph{ADEL}~\cite{burigana2026epistemic}, which uses \emph{abstract} epistemic actions in place of standard ones.
    We now provide a concise exposition of epistemic planning tasks in ADEL and refer to~\cite{burigana2026epistemic} for a more detailed account.
    
    Informally, a epistemic planning task is a triple $T = (s_0, \actionSet, \phi_g)$, where $s_0$ is the initial \emph{epistemic state}, representing the initial knowledge/beliefs configuration of a set of agents, $\actionSet$ is a non-empty set of \emph{abstract epistemic actions}, specifying how physical properties of the world and/or the knowledge/beliefs of agents can change over time, and $\phi_g$ is the \emph{goal formula}, expressing the ontic and/or epistemic conditions that need to be achieved.
    A \emph{solution} to an epistemic planning task is a sequence $\pi \in \actionSet^*$  of epistemic actions such that $\pi$ is applicable from $s_0$ and that applying $\pi$ to $s_0$ leads to an epistemic state that satisfies $\phi_g$.

    The competition considered problems ranging across three different levels of complexity, corresponding to specific fragments of ADEL-based epistemic planning, described in detail in Section~\ref{sec:ep-subtracks}.
    Each planner was provided with an epistemic planning specification in \emph{EPDDL} (Epistemic Planning Domain Definition Language), a novel language developed for the first edition of the Epistemic Track~\cite{burigana2026epistemic}.
    An EPDDL specification consists of a \emph{domain} file, a \emph{problem} file, and zero or more \emph{action-type library} files.
    The domain file specifies a \emph{lifted} representation of the universal aspects of the planning task, such as predicate signatures, and event/action schemata, which are parameterised by typed variables.
    The problem file provides the specific aspects of the task, including objects, agents, agent groups, initial epistemic state and goal formula.
    An action-type library file specifies a set of \emph{action types}, representing common observability patterns that can be used across different domains to define epistemic actions.
    For instance, a typical action scenario in epistemic planning involves agents doing something unbeknownst to others.
    Actions of this kind are called \emph{private}.
    If furthermore the effects of the action also involve modifying some physical property of the world, then we call it a \emph{private ontic} action.
    In action type libraries, we can define the private-ontic action type and instantiate it across several different domains to define different variations of private ontic actions, such as "Anne opens the door while some agents are distracted", or "Bob steals Carl's wallet".
    More details about action-type libraries can be found in~\cite{burigana2026epistemic}.

    Given an EPDDL specification, the lifted representation can be instantiated into a \emph{ground} epistemic planning problem.
    Each action schema combines an action type and a set of event schemata, which together are instantiated into a set of ground epistemic actions by replacing the parameters of the action with entities (objects, agents, or agent groups) of compatible types.
    We refer the reader to \cite{burigana2026epistemic} for the syntax and semantics of EPDDL and omit further details of the grounding process here.

    The output of an epistemic planner is a sequence of ground epistemic actions.
    Planners were required to provide their output in JSON format, either specifying a possibly empty array \texttt{[a\_1, \dots, a\_n]} of ground action names, or by returning \texttt{null} in case the search space was fully explored but no solution was found.

     \subsection{Track and Levels}\label{sec:ep-subtracks}
    The Epistemic Track at IPC 2026 was organised into one satisficing track, where domains were categorised into three levels called the \emph{Basic}, \emph{Intermediate}, and \emph{Hard} levels.
    These levels form a hierarchy of increasing expressivity rather than merely a partition according to instance size: moving from one level to the next enlarges the fragment of DEL required to represent the admissible states and actions, and consequently the expressive capabilities required of a planner.

    All submitted planners were required to support at least the \emph{Basic} level, whereas support for the \emph{Intermediate} and \emph{Hard} levels was optional.

    \paragraph{Basic level.}
    The Basic level considers multi-agent epistemic logic with propositional connectives and only \emph{knowledge} modalities.
    Epistemic states are therefore restricted to S5$_n$ states; that is, the accessibility relation of every agent is an equivalence relation.

    The admissible actions are \emph{public ontic actions}, \emph{public} and \emph{semi-private sensing actions}, and \emph{public} and \emph{semi-private announcements}.
    The difference between public and semi-private actions concerns what the agents observe: in a public action all agents observe its outcome, whereas in a semi-private action fully observant agents distinguish the possible outcomes while partially observant agents know that the action occurred but cannot distinguish which outcome occurred. This corresponds to the standard DEL distinction between fully and partially observable actions.
    
    A concrete example is provided by the \emph{Gossip} benchmark\footnote{All benchmarks are available at \url{https://github.com/ipc2026-epistemic/benchmarks}.}.
    Each agent has a secret, and an agent can communicate information about its secret to another agent. The action is encoded as a semi-private announcement (\Cref{lst:tell}).
    The sender and receiver are therefore fully observant, while every other agent is only partially observant. The latter know that communication occurred but do not learn its content. The two events distinguish the cases in which the sender's secret is true or false, with epistemic preconditions ensuring that the receiver initially does not know whether the secret holds. This illustrates the characteristic Basic-level setting: information can be revealed selectively without oblivious agents or false beliefs.
\begin{lstlisting}[language=EPDDL,label={lst:tell},caption={The action \texttt{tell} of the \emph{Gossip} domain.},captionpos={b}]
(:action tell
  :parameters  (?i ?j - agent | (/= ?i ?j))
  :action-type (semi-private-announcement
                 (e-tell-pos ?i ?j)
                 (e-tell-neg ?i ?j) )
  :observability-conditions
               (:and (?i Fully) (?j Fully) (default Partially))
)
    \end{lstlisting}

    The Basic benchmark set contains domains exhibiting different combinations of these features, including \emph{Active Muddy Child}, \emph{Consecutive Numbers}, \emph{Gossip}, and an epistemic version of \emph{Blocks World}. All the domains are presented in detail in \Cref{sec:ep-domains}.
    
    \paragraph{Intermediate level.}
    The Intermediate level substantially enlarges this fragment.
    It admits multi-agent \emph{belief} modalities (\emph{i.e.,} doxastic logic) together with \emph{common knowledge/belief}.
    Recall that common knowledge/belief of $\varphi$ among a group $G$ means, informally, that everybody in $G$ knows/believes $\varphi$, everybody knows/believes that everybody knows/believes it, and so on.
States at this level may, therefore, be either S5$_n$ or KD45$_n$, with the latter modeling \emph{belief} rather than necessarily truthful knowledge.
    Their accessibility relations are serial, transitive, and Euclidean, but need not be reflexive.
    Consequently, an agent may hold a false belief.
    
    The action library includes all Basic-level actions and additionally permits \emph{private ontic actions}, \emph{private} and \emph{quasi-private sensing actions}, and \emph{private} and \emph{quasi-private truthful announcements}.
    These introduce a third relevant perspective in addition to fully and partially observant agents: an \emph{oblivious} agent does not know that the action occurred and instead reasons as if nothing had happened.
    In DEL terms, private actions therefore contain a null event to which oblivious agents' event accessibility is directed.
    
    This distinction appears explicitly in the competition benchmarks.
    For example, the Intermediate \emph{Cloud Scheduling} domain contains an \texttt{observe-completion} action (\Cref{lst:obs-compl}) representing the successful completion of a running task.
    Unlike a Basic-level public ontic action, completion is observed by the scheduler, observer, and reporter but remains hidden from the tenants.
    The action therefore simultaneously changes the physical state, \texttt{completed} becomes true and \texttt{executing} false, and creates an asymmetry in the agents' beliefs about that change.
    Such private ontic change is precisely one of the capabilities introduced at the Intermediate level.
\begin{lstlisting}[language=EPDDL,label={lst:obs-compl},caption={The action \texttt{observe-completion} of the \emph{Cloud Scheduling} domain.},captionpos={b}]
(:event e-complete
  :parameters   (?t - task)
  :precondition (and  (executing ?t) (not (failed ?t)))
  :effects      (:and (completed ?t) (not (executing ?t)))
)

(:action observe-completion
  :parameters  (?t - task)
  :action-type (private-ontic
                 (e-complete ?t)
                 (nil) )
  :observability-conditions
               (:and (scheduler Fully) (observer Fully)
                     (reporter  Fully) (default  Oblivious) )
)
    \end{lstlisting}

    The Intermediate benchmark suite includes \emph{Blocks World}, \emph{Gossip}, \emph{Cloud Scheduling}, \emph{Selective Communication}, and \emph{Search and Rescue} (see \Cref{sec:ep-domains} for details).
    These domains exercise different aspects of the fragment.
    For example, Search and Rescue combines physical movement and rescue operations with sensing and announcements, whereas Cloud Scheduling makes extensive use of private ontic events to model information that is available to the cloud-management agents but initially hidden from tenants.
    
    \paragraph{Hard level.}
    The Hard level uses the same epistemic/doxastic language as the Intermediate level, but removes the restrictions on the DEL structures that may arise.
    States may be arbitrary epistemic states of DEL, and actions may be arbitrary DEL epistemic actions.
    The level therefore includes, but is not limited to, \emph{untruthful announcements}, \emph{non-deterministic ontic actions}, \emph{faulty sensing}, and arbitrary or deceptive observability patterns.
    
    Two benchmarks illustrate why this level is qualitatively different from the preceding ones.
    First, the Hard version of \emph{Blocks World} contains a \texttt{clumsy-stack} action whose physical outcome is non-deterministic (\Cref{lst:clumsy}).
    A clumsy agent attempting to stack one block onto another may either succeed or accidentally leave the block on the table.
    Both success and failure are designated events. Hence, unlike ordinary sensing, the alternatives correspond to genuinely different physical outcomes rather than different observations of a fixed world.
    Moreover, whether another agent observes the outcome is itself state-dependent: agents currently focused on the acting agent are fully observant, while the remaining agents are oblivious.
    This combines non-deterministic physical change with non-trivial observability.
\begin{lstlisting}[language=EPDDL,label={lst:clumsy},caption={The action \texttt{clumsy-stack} of the hard \emph{Blocks World} domain.},captionpos={b}]
(:action clumsy-stack
  :parameters  (?i - clumsy-agent ?b1 ?b2 - block ?t - table
                 | (and (/= ?b1 ?b2) (at ?i ?t)))
  :action-type (private-non-det-ontic
                   (e-clumsy-stack-success ?i ?b1 ?b2 ?t)
                   (e-clumsy-stack-fail    ?i ?b1 ?b2 ?t)
                   (nil) )
  :observability-conditions (:and
               (?i Fully)
               (:forall (?j - agent | (/= ?i ?j))
                 (?j (if (focused-on ?j ?i) Fully else Oblivious)) ))
)
    \end{lstlisting}

    Second, the Hard \emph{Gossip} benchmark explicitly models \emph{deception}.
    In addition to truthful communication, an impostor can lie to another agent.
    Here the sender is fully observant, the recipient has the special observability type \texttt{Deceived}, and all remaining agents are oblivious.
    The corresponding Hard action-type library defines the event relation of a deceived agent so that, from the actual event, the agent accesses the deceptive event rather than the actual one (\Cref{lst:priv-deception}).
    The distinction is fundamental: the recipient is neither merely uninformed nor merely uncertain about what occurred; its accessibility relation actively directs it towards an incorrect interpretation of the event.
    Hard Gossip goes even further, containing a \texttt{private-2x-deception} action type with \texttt{FalselyDeceived}, \texttt{TrulyDeceived}, \texttt{Spying}, and \texttt{Oblivious} perspectives.
    This permits scenarios in which agents disagree not only about the content of an action, but also about who is deceived or secretly observing it.
\begin{lstlisting}[language=EPDDL,label={lst:priv-deception},caption={The action type \texttt{private-deception} of the hard \emph{Gossip} domain.},captionpos={b}]
(:action-type private-deception
  :events     (?actual ?deceive ?nil)
  :observability-types
              (Fully Deceived Oblivious)
  :relations  (Fully  (:forall (?e - event) (?e ?e))
               Deceived (:and (?actual ?deceive)
                              (?deceive ?deceive)
                              (?nil ?nil))
               Oblivious (:forall (?e - event) (?e ?nil)) )
  :designated (?actual)
)
    \end{lstlisting}

     \newcommand{\jpm}{JPM-CPP}
\newcommand{\aletheia}{Aletheia}
\newcommand{\depth}{DEPTH}
\newcommand{\eplanning}{eplanning}
\newcommand{\plankBfs}{plank-bfs}

\subsection{Participants}\label{sec:ep-part}
    Four planners were submitted to the Epistemic Planning Track: \aletheia, \eplanning, \depth, and \jpm\footnote{The versions of the planners used in the competition are available at \url{https://github.com/ipc2026-epistemic}.}.
    The submissions cover a diverse range of approaches to epistemic planning, including direct search over DEL models, heuristic search with bisimulation-based state reduction, native EPDDL processing, and compilation into alternative finite-domain representations.
    The planners also differ in the fragments of the competition language that they target, with some focusing on the Basic and Intermediate levels and others aiming at the full DEL expressivity required by the Hard level.
    
    To facilitate participation, the competition organisers provided a toolkit called \texttt{plank}\footnote{The \texttt{plank} toolkit is publicly available at \url{https://github.com/a-burigana/plank}.} implementing several utilities and baseline planner.
    More specifically, \texttt{plank} can parse, type-check, and ground EPDDL specifications and can export them into a type-checked ground JSON representation, thereby allowing planners to support the competition language without implementing the complete EPDDL front-end themselves.
    It also provides the reference plan validator used in the competition.
    The baseline planner, called \plankBfs, performs a simple breadth-first search with bisimulation contractions and visited states check over the ground planning tasks.
    Several submitted systems build upon this infrastructure, while others implement their own EPDDL processing pipeline.
    
    We briefly describe each submitted planner below.
    
    \paragraph{\href{https://github.com/ipc2026-epistemic/aletheia}{\aletheia}.}
    \aletheia\ is a planner reasoning over Kripke models and product-update semantics.
    Its main feature is \emph{automatic strategy selection}: at planning time, the system inspects structural properties of the domain and dynamically chooses among Greedy Best-First Search (GBFS), Enforced Hill Climbing (EHC), and iterative-deepening AND--OR search (AO*).
    Search is guided by four complementary heuristics: an unsatisfied-goal counter, an epistemic-distance measure, a knowledge-spread heuristic for knowing-whether goals, and a world-count heuristic.
    For sensing domains, \aletheia\ generates conditional plans, which are validated branch-by-branch before being returned.
    The planner takes grounded JSON tasks as input.
    
    \paragraph{\href{https://github.com/ipc2026-epistemic/eplanning}{\eplanning}.}
    \eplanning\ is a self-contained C++ epistemic planner targeting the Basic and Intermediate levels.
    \eplanning\ has a native EPDDL grounder, which shares the same atom and event identifier space as the search layer, therefore avoiding the intermediate JSON representation.
    Search is organised as a four-pass cascade: greedy best-first search without contraction, greedy best-first search with S5 bisimulation contraction, weighted best-first search with S5, and breadth-first search with S5.
    The planner additionally employs three structural techniques: information-preservation pruning for actions that reduce to bisimulation identity in the current state, a two-tier under-approximation for handling KD45$_n$ belief-revision problems through its S5$_n$ kernel, and agent-symmetry detection to fold permutation-equivalent worlds during canonisation.
    
    \paragraph{\href{https://github.com/ipc2026-epistemic/depth}{\depth}.}
    \depth\ (DEL Epistemic Planner with Tier Heuristics) is a DEL-based planner built on top of \texttt{plank}, supporting EPDDL tasks across the Basic, Intermediate, and Hard levels.
    Its core algorithm, \emph{Epistemic H*}, is a two-queue best-first search.
    A primary queue, \textsc{Open}, prioritises successors that strictly improve the heuristic, while a secondary queue, \textsc{Incons}, retains the remaining successors.
    The latter preserves actions, such as announcements, sensing steps, or signal-passing actions, that may not improve the heuristic locally but can enable subsequent goal-achieving actions.
    When \textsc{Open} becomes empty, the states in \textsc{Incons} are returned to it.
    Goal progress is measured by the \emph{tier} heuristic, which decomposes the goal and counts its unsatisfied sub-formulas.
    The heuristic is deliberately inadmissible, while the two-queue mechanism is used to preserve completeness on finite DEL planning tasks.
    
    \paragraph{\href{https://github.com/ipc2026-epistemic/jpm-cpp}{\jpm}.}
    \jpm\ takes a compilation-based approach, translating selected EPDDL benchmark families into finite F-PDDL models that can be solved by the Justified Perspective Model (JPM) planner.
    Rather than providing a generic EPDDL interpreter, it uses domain-specific compilations that explicitly represent the epistemic information required by each supported benchmark family using finite variables.
    The pipeline grounds or normalises EPDDL input using \texttt{plank}, generates an F-PDDL representation, solves it using the JPM C++ search engine, and translates the resulting plan back into EPDDL action names.
    The translated plan is then checked using \texttt{plank validate}; thus, a solution to the compiled task is accepted only when it also validates against the original EPDDL semantics.
    For more complex domains, the compilation may use richer finite representations.     \newcommand{\amc}{\texttt{act-mud-child}}
\newcommand{\bwb}{\texttt{blk-world-bas}}
\newcommand{\cn}{\texttt{consec-num}}
\newcommand{\gosb}{\texttt{gossip-bas}}
\newcommand{\bwi}{\texttt{blk-world-int}}
\newcommand{\cs}{\texttt{cloud-sched}}
\newcommand{\gosi}{\texttt{gossip-int}}
\newcommand{\sr}{\texttt{search-rescue}}
\newcommand{\selc}{\texttt{selective-comm}}
\newcommand{\bwh}{\texttt{blk-world-hard}}
\newcommand{\gosh}{\texttt{gossip-hard}}

\subsection{Domains}\label{sec:ep-domains}
    This edition featured 11 epistemic planning domains across the three levels described in Section~\ref{sec:ep-subtracks}: 4 basic domains, 5 intermediate domains, and 2 hard domains.
    Among these, 6 out of the 11 domains were taken from the literature (possibly with slight modifications), and 5 were novel domains, including 2 domains submitted through the community call.
    Table~\ref{tab:ep-domains} lists the domains, whether they are (inspired) from the literature or novel, and their level.
    The \texttt{gossip} domain for epistemic planning and the \texttt{blocks-world} domain for classical planning are both simple in their basic version, yet easy to make more challenging by integrating extra features, making them excellent candidates for benchmarking.
    As a result, we considered three variations of both \texttt{gossip} and \texttt{blocks-world} domains, one for each level.
    The basic versions of the two domains were inspired from the literature, and the intermediate and hard variations added some additional elements of complexity to the domains.
    We now describe each domain in detail.
    
    \begin{table}[t]
        \centering
        \setlength{\tabcolsep}{8pt}
        \renewcommand{\arraystretch}{1.1}
        \newcommand{\submitted}{\textcolor{blue}{$\star$}}
        \begin{tabular}{lll}
            \toprule
            \textbf{Domain}                     & \textbf{Origin}          & \textbf{Level}                \\
            \midrule
            \amc  & From literature          & \multirow{4}{*}{Basic}        \\
            \bwb  & Inspired from literature &                               \\
            \cn   & Inspired from literature &                               \\
            \gosb & Inspired from literature &                               \\
            \midrule
            \bwi  & Novel                    & \multirow{5}{*}{Intermediate} \\
            \cs   & Novel~\submitted         &                               \\
            \gosi & Inspired from literature &                               \\
            \sr   & Novel~\submitted         &                               \\
            \selc & From literature          &                               \\
            \midrule
            \bwh  & Novel                    & \multirow{2}{*}{Hard}         \\
            \gosh & Novel                    &                               \\
            \bottomrule
        \end{tabular}
        \caption{Benchmark domains, their origin, and level. \textcolor{blue}{$\star$} marks novel domains
        submitted through the community call.}
        \label{tab:ep-domains}
    \end{table}

    \paragraph{\amc.}
        This is a variant, proposed by \citet{kominisF/2015/Beliefs}, of the classic \emph{Muddy Children} puzzle.
        The original problem goes as follows \citep{faginRJY/2004/Reasoning}:
        \begin{quote}
            Imagine $n$ children playing together.
            The mother of these children has told them that if they get dirty there will be severe consequences.
            So, of course, each child wants to keep clean, but each would love to see the others get dirty.
            Now it happens during their play that some of the children, say $m$ of them, get mud on their foreheads.
            Each can see the mud on others but not on his own forehead.
            So, of course, no one says a thing.
            Along comes the father, who says, ``At least one of you has mud on your forehead,'' thus expressing a fact known to each of them before he spoke (if $m > 1$).
            The father then asks the following question, over and over: ``Does any of you know whether you have mud on your own forehead?''
            Assuming that all the children are perceptive, intelligent, truthful, and that they answer simultaneously, what will happen?
        \end{quote}
    
        In \citeauthor{kominisF/2015/Beliefs}'s variant, a particular child must actively find out whether he is muddy or not.
        The child can ask individually each other child $i$ whether $i$ knows he is muddy, with all other children listening the answer.

    \paragraph{\bwb.}
        This is the standard Blocks World problem of classical planning~\citep{russell2020artificial}.
        In this domain, a robotic arm manipulates a set of blocks on a flat table to transition from an initial stacking configuration to a goal configuration.
        The initial configuration of the blocks is entirely known by the agent.
        In other words, the agent has no uncertainty about the initial configuration.
        The robotic arm can pick up a clear block (namely, one with no other blocks on top of it), and then stack it on top of a second clear block, or place it on the table.
        All actions are \emph{deterministic, public ontic} actions.
    
    \paragraph{\cn.}
        This domain was originally defined by \citet{ditmarschH/2015/One}.
        Two agents, Anne and Bob, are given two consecutive numbers between $0$ and some given maximum number $N$.
        Both agents commonly know that this happens, but they only get to see their own number.
        Agents can publicly announce whether they know that the other agent has some number.
        Typical goals include the agents learning each other's numbers, or higher-order knowledge about the numbers held by the agents.
    
    \paragraph{\gosb.}
        There are different variations of the Gossip problem \citep{attamahMHD/2014/Knowledge,vanditmarsch/2016/Epistemic,vanditmarschHJPR/2017/Epistemic}.
        For the basic version, we consider the following:
        There are $n$ agents in the same room, each holding a secret (a proposition).
        Agents can truthfully whisper their secrets individually to some other agent, while the remaining ones observe.
        Therefore, each announcement is \emph{semi-private}: the announcer and the recipient of the value of the secret know the content of the announcement, while the remaining agents are uncertain about it.
        There are different kinds of goals, including all (or some) agents learning all (or some) secrets, agents having false beliefs about others' beliefs, and agents not knowing the secrets of others.
    
    \paragraph{\bwi.}
        The intermediate version of the Blocks World domain extends the basic one in several ways.
        There are now multiple robotic arms and multiple tables where the blocks can be stacked.
        Each agent is assigned one or more tables.
        If an agent is assigned with a table, then it can move the blocks that are stacked on top of it.
        Agents can perform all actions in the basic version of the domain, plus three new actions:
        An agent can give a block that it picked up to a second agent; an agent can publicly focus on a second agent; and an agent can privately announce the position of a block to a second agent.
        If agent $i$ is focused on agent $j$, then $i$ is going to be able to observe all the moving actions performed by $j$.
        The agents that are not focused on $j$ are oblivious, meaning that they do not observe the action.
        Note that all actions that affect the position of blocks are now \emph{deterministic, private ontic} actions.
        Focus-changing actions are \emph{public ontic} actions, and communications are \emph{private announcements}.
    
    \paragraph{\cs.}
        The domain models a shared cloud infrastructure for the execution of tasks used by tenant agents and three host agents: the scheduler, observer, and reporter.
        The problem consists to coordinating the execution of the tasks while managing the knowledge of the agents about the status of the tasks.
        The scheduler privately senses each submitted task's workload, then publicly schedules it; scheduled tasks are publicly started.
        The observer detects successful completion or failure, an outcome known to the host team but hidden from tenants.
        The scheduler may publicly reschedule a failed task at most once; the reporter validates completed tasks and privately reports validated completion to the task's owner.
        Tenants are otherwise passive and do not learn about other tenants' tasks.
        A typical goal is to bring submitted tasks to a terminal state and, for successful tasks, ensure they are validated and their owners know they are complete; failed tasks may be recovered through the one permitted rescheduling attempt.
    
    \paragraph{\gosi.}
        For the intermediate version of the Gossip problem, we consider the following:
        There are $n$ agents, each in a separate room, each holding a secret (a proposition).
        Agents can truthfully communicate their secrets individually to some other agent by calling them on the phone.
        As a result, each announcement is \emph{private}: the agents in the call know about the announcement, while the remaining ones believe that no communication is taking place.
        The goals are the same as in the basic variation.
    
    \paragraph{\sr.}
        This domain models a cooperative problem where specialized agents collaborate under partial observability and uncertainty to locate, secure, and save victims across interconnected locations.
        The domain involves three distinct types of agents with complementary roles: drones (scouts), firefighters (hazard responders), and ambulances (rescue units).
        All agents can publicly move between adjacent locations.
        Drones can sense for the presence of victims (privately) or fire (semi-privately) at a target location, and can subsequently share their findings with the team via public communication actions.
        Once they know that a fire is actively present, firefighters can publicly extinguish a fire at their location.
        When a fire is extinguished in a location, ambulances can (publicly) rescue the victims at their location.
        The goal is for agents to cooperate to locate and extinguish fires and to safely extract all victims.
    
    \paragraph{\selc.}
        This domain was originally defined by \citet{kominisF/2015/Beliefs}.
        There are $n$ agents in a corridor with $r \geq 2$ rooms.
        All agents are initially in room $2$, and this is commonly known.
        The agents can move freely from one room to the adjacent one, and learn and share some piece of information (denoted by a single atomic proposition).
        To learn the value of the information, an agent must be in the last room.
        The agents can truthfully share their belief about the information to whoever is in the same room, or in an adjacent room.
        The goals include the belief of all or some agents about the truth of the information.
    
    \paragraph{\bwh.}
        The hard variation of the Blocks World domain extends the intermediate one by adding ``clumsy-stack'' actions.
        Some of the agents are clumsy, so when they try to stack a block on top of a second one, the block they are holding might slip and end up on the nearest table.
        Since there is no way in which we can \emph{a priori} know whether the block will be successfully stacked, or if it will fall on the table, all clumsy-stack actions are \emph{non-deterministic} actions.
    
    \paragraph{\gosh.}
        The hard version of the Gossip problem generalises the intermediate one by introducing two new types of agents: \emph{impostors} and \emph{detectives}.
        Impostor agents will always lie about the value of their secret, while normal agents will still be truthful.
        When an impostor announces its secret to a normal agent, the latter will be deceived and will believe what the impostor announced.
        Conversely, detectives can spot impostors: when an impostor lies to a detective, the detective will come to believe the opposite of what the impostor announced.
        However, the impostors do not know who the detectives are, so after a lie an impostor will believe to have deceived the detective.
        We call this a \emph{double deception}: the impostor believes to have successfully deceived the detective, while in reality it is the impostor who is been deceived.
        Finally, detectives can privately give earpieces to normal agents.
        When a normal agent has an earpiece, it will be able to listen when an impostor lies to a detective, while the impostor is going to believe that the normal agent is oblivious about the communication.
        
        The hard version of the Gossip problem aims at testing epistemic planners on complex, non-standard observability patterns.
        Indeed, the event model of a lie describes several different observability types corresponding to different groups of agents: the liar, the detectives, the normal agents with an earpiece, and the ones without.
         \subsection{Results}\label{sec:ep-res}
    \paragraph{Evaluation Setup.}
    The primary objective of the competition was satisficing epistemic planning, where planners were tasked with returning a valid plan (not necessarily optimal) achieving the specified epistemic and ontic goals.
    As a result, planners were ranked primarily according to \emph{coverage}, defined as the total number of correctly solved instances.
    All candidate plans produced by participating planners were formally validated using the validator provided by the \texttt{plank} toolkit for epistemic planning.
    
Each problem instance was evaluated under strict computational limits:
    \begin{compactitem}
        \item CPU Time limit: A maximum timeout of $20$ minutes ($1{,}200$ seconds) per instance.
        \item Memory limit: A maximum allocated resident memory of $16$\,GB per instance.
        \item Repetitions: Each instance was executed over $3$ independent trials; reported execution times and memory usages correspond to the arithmetic mean across these runs.
        \item Hardware specifications: Evaluations were carried out on a cluster powered by Intel\textregistered{} Xeon\textregistered{} Gold 6248 CPUs clocked at $2.50$\,GHz.
    \end{compactitem}
    
    \paragraph{Results Analysis.}
    Table~\ref{tab:iepc-ranking} summarizes the global ranking, coverage, average runtime across all instances (in seconds), average runtime over successfully solved instances (in seconds), and average memory usage on solved instances (in MB).
    
    \begin{table}[t]
    \centering
    \small
    \begin{tabular}{l@{~~\,}rcccc}
        \toprule
        Planner                     &              & Coverage    & Avg.\ Time     & Avg.\ Time (Solved) & Avg.\ Memory (Solved) \\
        \midrule
        \eplanning                  & \goldmedal   & \textbf{61} & \textbf{555.9} & 28.9                & \textbf{193.8}        \\
        \depth                      & \silvermedal & 53          & 594.3          & 35.3                & 608.5                 \\
        \jpm                        & \bronzemedal & 52          & 673.8          & 56.0                & 596.2                 \\
        \aletheia                   &              & 35          & 801.5          & 28.0                & 1086.9                \\
        \rowcolor{red!10}
        \textcolor{red}{\plankBfs}  &              & 24          & 926.2          & \textbf{9.7}        & 592.7                 \\
        \bottomrule
    \end{tabular}
    \caption{Ranking of the Epistemic Planning Track. The baseline planner is highlighted in red.}
    \label{tab:iepc-ranking}
\end{table}
     
    The \eplanning\ solver secured first place by solving $61$ out of $100$ instances.
    Despite its higher number of solved instances of the winner, the average solving time of \eplanning\ was lower than the second- and third-place planners, and the memory usage was the lowest among all participants, demonstrating not only superior coverage but also better performances and memory handling.
    The runner-up position was claimed by \depth\ with $53$ solved instances, closely followed by \jpm\ with $52$ solved instances.
    The two planners exhibited similar memory usage, but quite different time performances, with \depth\ being ${\sim}0.6$ times faster than \jpm.
    \aletheia\ resolved $35$ instances, exhibiting competitive solve speeds, but a substantially higher memory requirement.
    Finally, the baseline planner provided in the \texttt{plank} toolkit solved $24$ instances, primarily confined to small-scale, basic domains.

    \begin{table}[t]
    \NumericTableSetup
    \begin{NumericTableBox}
        \rowcolors{2}{gray!10}{white}
        \begin{tabular}{l *{15}{r}}
            \toprule
            Planner &
            ~~~~~\rotatebox{90}{\amc}  &
            ~~~~~\rotatebox{90}{\bwb}  &
            ~~~~~\rotatebox{90}{\cn}   &
            ~~~~~\rotatebox{90}{\gosb} &
            ~~~~~\rotatebox{90}{\bwi}  &
            ~~~~~\rotatebox{90}{\cs}   &
            ~~~~~\rotatebox{90}{\gosi} &
            ~~~~~\rotatebox{90}{\sr}   &
            ~~~~~\rotatebox{90}{\selc} &
            ~~~~~\rotatebox{90}{\bwh}  &
            ~~~~~\rotatebox{90}{\gosh} &
            ~~~~~
            ~~~~~\rotatebox{90}{Basic} &
            ~~~~~\rotatebox{90}{Intermediate} &
            ~~~~~\rotatebox{90}{Hard} &
            ~~~~~
            ~~~~~$\Sigma$ \\
            \midrule
            \aletheia                  & \textbf{9} & \textbf{5} & 4          & 4          & 1          & 6           & 2          & 0          & 0           & 1          & 3          & 22          & 9           & 4          & 35          \\
            \depth                     & 4          & 2          & 4          & 4          & \textbf{5} & 7           & 4          & 7          & \textbf{10} & \textbf{2} & 4          & 14          & \textbf{33} & 6          & 53          \\
            \eplanning                 & 7          & 3          & 7          & 5          & \textbf{5} & \textbf{10} & \textbf{8} & \textbf{8} & 0           & \textbf{2} & \textbf{6} & 22          & 31          & \textbf{8} & \textbf{61} \\
            \jpm                       & 4          & \textbf{5} & \textbf{9} & \textbf{6} & 1          & \textbf{10} & 6          & 4          & 7           & 0          & 0          & \textbf{24} & 28          & 0          & 52          \\
            \rowcolor{red!10}
            \textcolor{red}{\plankBfs} & 4          & 1          & 1          & 1          & 2          & 6           & 1          & 3          & 3           & 0          & 2          & 7           & 15          & 2          & 24          \\
            \midrule
            Total                      & 10         & 10         & 10         & 9          & 10         & 10         & 8           & 8          & 10         & 5           & 10         & 39          & 46          & 15         & 100         \\
            \bottomrule
        \end{tabular}
    \end{NumericTableBox}
    \caption{Per-domain, per-level, and total coverage of planners in the Epistemic Track. The baseline planner is highlighted in red.}
    \label{tab:iepc-coverage}
\end{table}
 
    On the basic instances, \jpm\ leads with a 24/39 coverage (61.5\%).
    \aletheia\ and \eplanning\ are close behind, each solving 22/39 instances (56.4\%).
    Intermediate instances favor \depth, which solves 33/46 instances (71.7\%), with \eplanning\ next at 31/46 (67.4\%) and \jpm\ at 28/46 (60.9\%).
    On the hard instances, \eplanning\ is the strongest planner, solving 8/15 problems (53.3\%), followed by \depth, who solves solves 6/15 instances (40.0\%), and \aletheia, with 4/15 solved problems (26.7\%).

    The results conceals substantial differences in terms of difficulty: \eplanning\ performs strongly across all three levels, \depth\ has the best coverage in the Intermediate level and average results on the remaining levels, and \jpm\ scores the best results in the Basic level, and strong results in the Intermediate level, but has lower coverage on hard instances.
    Overall, the results suggest that no planner is uniformly best.
    
    The results on the Basic level show different specializations: \aletheia\ performs best on \amc, while \jpm\ leads on \cn\ and \gosb; the two planners tie on \bwb.
    At the Intermediate level, \eplanning\ is especially effective, solving every \cs, \gosi, and \sr\ instance.
    \jpm\ also solves all \cs instances, while \depth\ leads \selc\ with complete coverage.
    In \bwi, \depth\ and \eplanning\ tie at 5/10 solved problems (50\%).
    For the hard domains, \eplanning\ leads \gosh\ with 6/10 solved instances (60\%) and ties with \depth\ on \bwh\ solving 2/5 problems (40\%).
    \depth's complete coverage on \selc\ and \eplanning's complete results on \cs, \gosi, and \sr\ are the table's only 100\% domain-level coverages.

    Figure~\ref{fig:coverage-survival} shows an evolution of coverage over time for all solvers.
    \eplanning\ is strongest both in solving time performances and coverage, solving 47 of the 100 benchmarks within one second, followed by \jpm\ (25), \depth\ (22), \aletheia\ (20), and finally \plankBfs\ (13).
    At 100 seconds, \eplanning\ leads with 58 solved benchmarks, followed by \depth\ (47), \jpm\ (46), \aletheia\ (33), and \plankBfs\ (23).
    The results indicate that \eplanning\ combines the fastest early coverage with the highest overall coverage, whereas the other solvers gain coverage more gradually.

    \definecolor{palette1}{HTML}{8AC926}    \definecolor{palette2}{HTML}{1982C4}    \definecolor{palette3}{HTML}{6A4C93}    \definecolor{palette4}{HTML}{FFCA3A}    \definecolor{palette5}{HTML}{FF595E}    

\begin{figure}[t]
    \centering
    \begin{tikzpicture}
        \begin{axis}[
            width=\linewidth,
            height=0.55\linewidth,
            xlabel={CPU time (seconds, log)},
            xlabel style={yshift=-3pt},
            ylabel={Coverage},
            xmode=log,
            log basis x=10,
            xmin=0.005, xmax=1500,
ymin=0, ymax=70,
            ytick distance=10,
            grid=major,
            grid style={dotted},
            tick style={draw=none},
            every axis plot/.append style={line cap=round, line join=round},
            cycle list={
                {palette1, loosely dotted},
                {palette2, dashdotted},
                {palette3, solid},
                {palette4, densely dashed},
                {palette5, loosely dashed},
            },
            legend style={at={(0.5,-0.2)}, anchor=north, legend columns=5},
        ]
        
        \addplot+[no marks, line width=1.1pt, sharp plot] coordinates
            {(0.001,0) (0.045980,0) (0.045980,1) (0.046068,1) (0.046068,2) (0.049076,2) (0.049076,3) (0.053463,3) (0.053463,4) (0.058735,4) (0.058735,5) (0.063370,5) (0.063370,6) (0.063948,6) (0.063948,7) (0.064582,7) (0.064582,8) (0.064601,8) (0.064601,9) (0.087157,9) (0.087157,10) (0.110591,10) (0.110591,11) (0.153705,11) (0.153705,12) (0.295434,12) (0.295434,13) (0.437138,13) (0.437138,14) (0.442204,14) (0.442204,15) (0.447398,15) (0.447398,16) (0.452442,16) (0.452442,17) (0.525823,17) (0.525823,18) (0.530769,18) (0.530769,19) (0.840529,19) (0.840529,20) (1.037343,20) (1.037343,21) (2.161810,21) (2.161810,22) (3.583922,22) (3.583922,23) (3.661682,23) (3.661682,24) (5.837125,24) (5.837125,25) (6.039217,25) (6.039217,26) (24.323255,26) (24.323255,27) (41.738245,27) (41.738245,28) (63.403955,28) (63.403955,29) (76.857065,29) (76.857065,30) (97.447055,30) (97.447055,31) (97.877752,31) (97.877752,32) (98.812663,32) (98.812663,33) (198.929320,33) (198.929320,34) (228.045558,34) (228.045558,35) (1500,35)};
        
        \addlegendentry{\aletheia}
        
        \addplot+[no marks, line width=1.1pt, sharp plot] coordinates
            {(0.001,0) (0.016200,0) (0.016200,1) (0.017321,1) (0.017321,2) (0.024559,2) (0.024559,3) (0.026540,3) (0.026540,4) (0.029742,4) (0.029742,5) (0.032672,5) (0.032672,6) (0.032931,6) (0.032931,7) (0.034386,7) (0.034386,8) (0.042185,8) (0.042185,9) (0.058460,9) (0.058460,10) (0.117802,10) (0.117802,11) (0.121282,11) (0.121282,12) (0.142492,12) (0.142492,13) (0.188296,13) (0.188296,14) (0.204105,14) (0.204105,15) (0.272862,15) (0.272862,16) (0.304767,16) (0.304767,17) (0.308660,17) (0.308660,18) (0.332086,18) (0.332086,19) (0.404300,19) (0.404300,20) (0.500761,20) (0.500761,21) (0.823710,21) (0.823710,22) (1.090072,22) (1.090072,23) (1.231427,23) (1.231427,24) (1.238276,24) (1.238276,25) (1.593754,25) (1.593754,26) (1.713453,26) (1.713453,27) (2.656219,27) (2.656219,28) (2.897624,28) (2.897624,29) (2.982227,29) (2.982227,30) (3.334546,30) (3.334546,31) (4.922423,31) (4.922423,32) (6.168194,32) (6.168194,33) (6.267939,33) (6.267939,34) (7.951289,34) (7.951289,35) (8.672806,35) (8.672806,36) (12.804236,36) (12.804236,37) (19.866486,37) (19.866486,38) (26.448842,38) (26.448842,39) (29.072961,39) (29.072961,40) (34.805906,40) (34.805906,41) (37.812261,41) (37.812261,42) (55.010252,42) (55.010252,43) (56.069642,43) (56.069642,44) (59.280230,44) (59.280230,45) (64.707681,45) (64.707681,46) (86.882978,46) (86.882978,47) (107.500502,47) (107.500502,48) (186.436088,48) (186.436088,49) (186.977758,49) (186.977758,50) (206.819473,50) (206.819473,51) (219.973660,51) (219.973660,52) (354.836589,52) (354.836589,53) (1500,53)};
        
        \addlegendentry{\depth}
        
        \addplot+[no marks, line width=1.1pt, sharp plot] coordinates
            {(0.001,0) (0.013710,0) (0.013710,1) (0.013800,1) (0.013800,2) (0.013872,2) (0.013872,3) (0.013940,3) (0.013940,4) (0.014344,4) (0.014344,5) (0.014476,5) (0.014476,6) (0.014660,6) (0.014660,7) (0.014676,7) (0.014676,8) (0.015894,8) (0.015894,9) (0.016209,9) (0.016209,10) (0.016900,10) (0.016900,11) (0.017162,11) (0.017162,12) (0.017273,12) (0.017273,13) (0.017707,13) (0.017707,14) (0.020195,14) (0.020195,15) (0.020326,15) (0.020326,16) (0.020814,16) (0.020814,17) (0.021057,17) (0.021057,18) (0.021579,18) (0.021579,19) (0.023424,19) (0.023424,20) (0.023941,20) (0.023941,21) (0.025768,21) (0.025768,22) (0.027317,22) (0.027317,23) (0.027797,23) (0.027797,24) (0.030786,24) (0.030786,25) (0.033283,25) (0.033283,26) (0.037956,26) (0.037956,27) (0.037987,27) (0.037987,28) (0.040638,28) (0.040638,29) (0.043877,29) (0.043877,30) (0.050778,30) (0.050778,31) (0.053374,31) (0.053374,32) (0.058348,32) (0.058348,33) (0.081961,33) (0.081961,34) (0.101101,34) (0.101101,35) (0.109627,35) (0.109627,36) (0.120561,36) (0.120561,37) (0.127195,37) (0.127195,38) (0.149201,38) (0.149201,39) (0.195804,39) (0.195804,40) (0.196566,40) (0.196566,41) (0.213100,41) (0.213100,42) (0.290152,42) (0.290152,43) (0.535018,43) (0.535018,44) (0.702961,44) (0.702961,45) (0.820905,45) (0.820905,46) (0.863609,46) (0.863609,47) (1.155603,47) (1.155603,48) (1.648028,48) (1.648028,49) (1.940297,49) (1.940297,50) (2.015481,50) (2.015481,51) (2.076763,51) (2.076763,52) (2.460966,52) (2.460966,53) (3.720118,53) (3.720118,54) (6.368998,54) (6.368998,55) (13.963215,55) (13.963215,56) (21.168841,56) (21.168841,57) (28.745214,57) (28.745214,58) (107.726237,58) (107.726237,59) (218.756252,59) (218.756252,60) (312.313690,60) (312.313690,61) (1028.124732,61) (1028.124732,62) (1500,62)};
        
        \addlegendentry{\eplanning}
        
        \addplot+[no marks, line width=1.1pt, sharp plot] coordinates
            {(0.001,0) (0.169522,0) (0.169522,1) (0.171422,1) (0.171422,2) (0.183728,2) (0.183728,3) (0.195715,3) (0.195715,4) (0.197999,4) (0.197999,5) (0.200480,5) (0.200480,6) (0.202961,6) (0.202961,7) (0.219737,7) (0.219737,8) (0.227004,8) (0.227004,9) (0.232007,9) (0.232007,10) (0.233945,10) (0.233945,11) (0.245840,11) (0.245840,12) (0.247372,12) (0.247372,13) (0.250013,13) (0.250013,14) (0.258334,14) (0.258334,15) (0.305011,15) (0.305011,16) (0.319361,16) (0.319361,17) (0.388952,17) (0.388952,18) (0.428787,18) (0.428787,19) (0.430070,19) (0.430070,20) (0.458394,20) (0.458394,21) (0.510639,21) (0.510639,22) (0.535264,22) (0.535264,23) (0.561405,23) (0.561405,24) (0.750892,24) (0.750892,25) (1.020229,25) (1.020229,26) (1.123194,26) (1.123194,27) (1.136955,27) (1.136955,28) (1.215024,28) (1.215024,29) (1.690856,29) (1.690856,30) (1.900990,30) (1.900990,31) (1.912551,31) (1.912551,32) (2.186713,32) (2.186713,33) (3.054520,33) (3.054520,34) (3.187433,34) (3.187433,35) (3.274206,35) (3.274206,36) (3.807333,36) (3.807333,37) (5.019812,37) (5.019812,38) (5.509401,38) (5.509401,39) (11.336120,39) (11.336120,40) (11.759947,40) (11.759947,41) (17.249278,41) (17.249278,42) (21.942386,42) (21.942386,43) (51.955907,43) (51.955907,44) (80.603475,44) (80.603475,45) (85.594530,45) (85.594530,46) (116.220645,46) (116.220645,47) (126.772702,47) (126.772702,48) (157.041430,48) (157.041430,49) (183.683336,49) (183.683336,50) (381.013596,50) (381.013596,51) (409.006163,51) (409.006163,52) (1149.200212,52) (1500,52)};
        
        \addlegendentry{\jpm}
        
        \addplot+[no marks, line width=1.1pt, sharp plot] coordinates
            {(0.001,0) (0.008704,0) (0.008704,1) (0.009073,1) (0.009073,2) (0.021454,2) (0.021454,3) (0.023212,3) (0.023212,4) (0.024036,4) (0.024036,5) (0.048588,5) (0.048588,6) (0.049155,6) (0.049155,7) (0.055276,7) (0.055276,8) (0.136849,8) (0.136849,9) (0.147808,9) (0.147808,10) (0.149477,10) (0.149477,11) (0.213337,11) (0.213337,12) (0.667847,12) (0.667847,13) (3.721819,13) (3.721819,14) (3.888088,14) (3.888088,15) (4.503691,15) (4.503691,16) (4.707151,16) (4.707151,17) (6.467944,17) (6.467944,18) (7.550187,18) (7.550187,19) (7.783457,19) (7.783457,20) (10.882047,20) (10.882047,21) (13.489044,21) (13.489044,22) (26.891355,22) (26.891355,23) (131.804084,23) (131.804084,24) (1500,24)};
        
        \addlegendentry{\plankBfs}
        \end{axis}
    \end{tikzpicture}
    \caption{Coverage over time for each solver.}
    \label{fig:coverage-survival}
\end{figure}
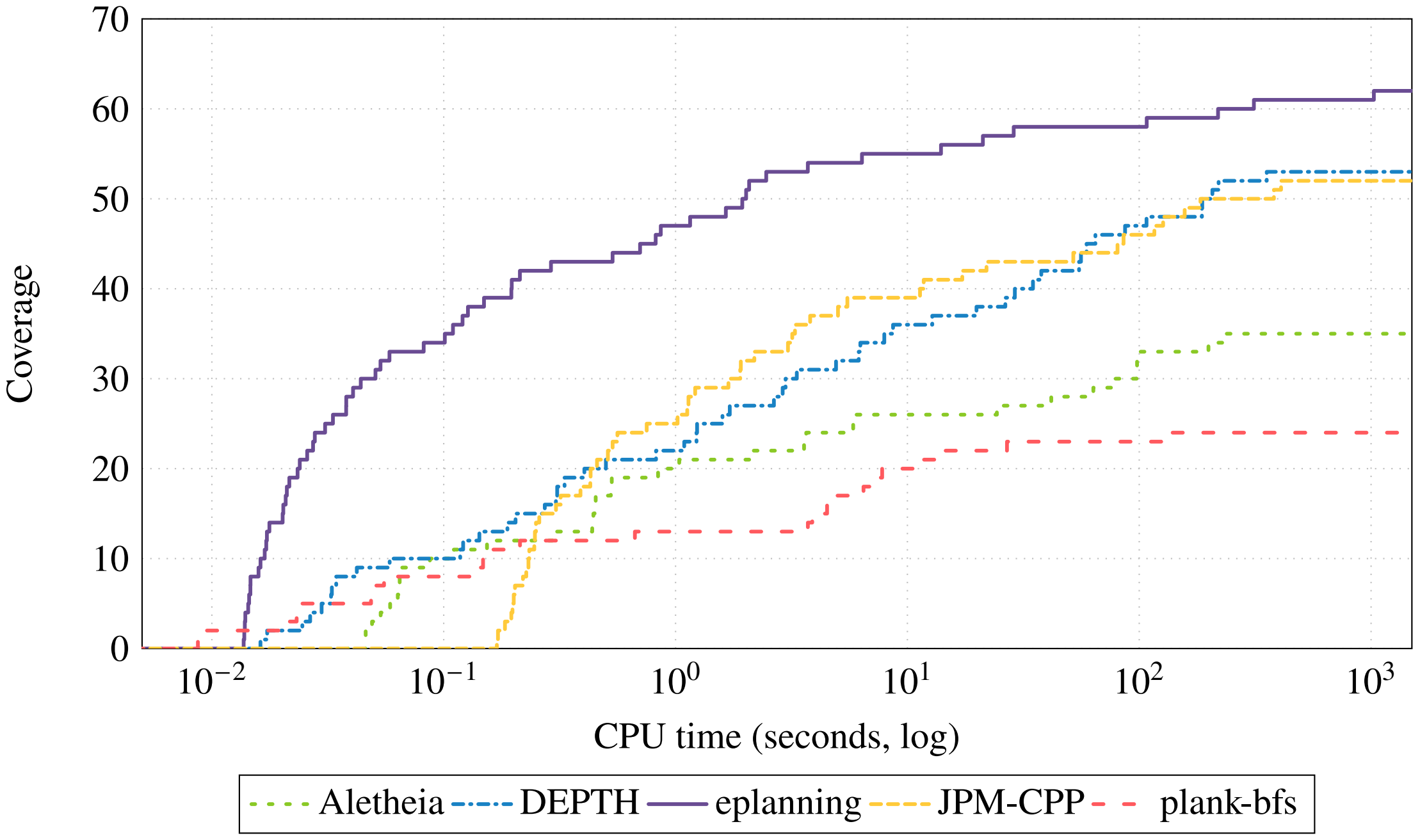

    \paragraph{Unsolved Instances.}
    In total, 84/100 instances were solved by at least one planner, leaving 16 problems globally unsolved.
    These were mainly Blocks World and Gossip problems of considerable size.
    In the Basic level, planners could not solve instances of \bwb\ with 35, 40, 45, or 50 blocks, nor problems of \gosb\ with 11 or 13 agents. 
    In the Intermediate level, \gosi\ instances with 3 tables, 4 or more agents, and 6 or more blocks went unsolved, while in the Hard level \bwh\ problems with 4 or more agents, and \gosh\ instances with 6 or more agents where the goal required the impostor to be deceived were not solved by any planner.

    There are two main complexity factors that characterise these instances.
    In the case of Blocks World domains, instances with a higher number of entities (blocks, tables, agents) entail action sets of considerable size, leading to significant combinatorial explosion in the size of the search space.
    Conversely, a higher number of agents in Gossip domains impact on the size of the epistemic states visited during search, that can be exponential in the number of agents in DEL-based epistemic planners such as \aletheia, \depth, and \eplanning.

     \subsection{Conclusions}\label{sec:ep-concl}
    The inaugural edition of the Epistemic Track at IPC 2026 marks an important milestone for the epistemic planning community.
    Compared with more established areas of automated planning, epistemic planning is a relatively young and fragmented field.
	Its problems are studied under different semantic frameworks, and existing approaches vary substantially in their expressive power and underlying assumptions.
	This diversity makes it challenging to define benchmarks that can be represented and interpreted consistently across planners.
	For almost two decades, the lack of a suitable benchmark language has hindered systematic comparison and evaluation.

    EPDDL provides a common language for representing epistemic planning domains, while \texttt{plank} offers a broad set of tools for parsing, type-checking, grounding, debugging, and validating EPDDL specifications.
	Together, they provided a solid foundation for the organisation of the track at IPC 2026, and can support future editions of the track.
	The first IPC editions helped shape the development of automated planning; we hope that this edition of the Epistemic Track, and those that follow, will similarly foster progress in epistemic planning by strengthening its shared infrastructure and bringing researchers together around common benchmarks.
    
    The track also stimulated the development of three new epistemic planners and brought two new domain submissions.
	These are encouraging signs of the community's potential for growth.
	Most of the submitted planners were based on Dynamic Epistemic Logic, with \jpm\ as an exception.
	In future editions, we hope to see approaches grounded in a broader range of formalisms, including planners based on belief-base semantics.
	To support this diversity, we plan to develop translation utilities in \texttt{plank} that will make it easier to use EPDDL specifications with planners based on different representations and semantics.
    
    The competition results point to two important directions for future work.
	First, epistemic planners need to navigate large search spaces more effectively.
	This calls for adapting and developing search techniques from classical planning, including informative heuristics, pruning methods, and strategies that exploit the structure of epistemic domains.
	Such techniques will need to account for the additional complexity introduced by reasoning about agents' knowledge and beliefs.
    
    Second, epistemic planners need more succinct representations of epistemic states.
	Techniques based on bisimulation contractions can reduce redundant structure in epistemic states, but may not be sufficient for the large or highly structured states that arise during planning.
	More compact representations, such as symbolic or factored encodings that capture regularities and shared structure, could reduce memory use and make state construction and comparison more efficient.
Progress on both search techniques and state representation will be essential to scaling epistemic planners to more demanding benchmarks.

\section{Numeric Planning Track}
\label{sec:numeric}

In this section we report on the numeric track of the planning competition. We start with the numeric planning problem, which is the computational task targeted by the planners participating in this track, and its description language. Then we report on the planners participating in the competition, the domains used to test their performance, and an analysis of the results.

\subsection{Background}
A numeric planning problem is a tuple $\Pi = \langle F, X, A, I, G\rangle$, where
$F$ is a set of Boolean state variables and $X$ is a set of numeric state
variables. Let $\Phi$ be the set of conditions built from Boolean conditions over
$F$ and \emph{linear} numeric expressions over $X$, for example
$(x + y \leq 5) \vee (a \wedge b)$. The set $A$ contains actions
$\langle \operatorname{pre}, \operatorname{eff}, c\rangle$, where $c$ is a
positive constant cost, $\operatorname{pre} \in \Phi$ is the precondition, and
$\operatorname{eff}$ is a set of assignments $v \gets \xi$ such that
$\xi \in \{\top, \bot\}$ if $v \in F$, and $\xi$ is a \emph{linear} numeric
expression if $v \in X$. The goal is a condition $G \in \Phi$, and $I$ is an
initial assignment to all variables in $F \cup X$.

A solution is a sequence of actions $\pi$ that is executable from $I$ and whose
execution satisfies $G$. The cost of $\pi$ is $\sum_{a \in \pi} c(a)$, and an
optimal plan is one of minimal cost.

The competition considered two fragments of this general setting. In
\emph{Linear Numeric Planning} (LNP), numeric effects may assign arbitrary linear
expressions to numeric variables, for example $x \gets 2x + 3y + 1$. In
\emph{Simple Numeric Planning} (SNP), numeric effects are restricted to
increments and decrements by a constant, for example $x \gets x + 5$. LNP
subsumes SNP.

Each planner is provided with a numeric planning problem in the standard PDDL 2.1, level 2, representation~\cite{FoxLong2003PDDL21}, consisting of a domain file and a problem file. The domain file specifies the problem-independent knowledge in a \emph{lifted} form: action schemas are parameterised by typed variables, and Boolean and numeric state variables are represented through predicate and function symbols with typed arguments. The problem file specifies the objects available in a particular instance, together with the initial state and the goal.

Given a problem instance, the lifted representation can be instantiated into a \emph{ground} planning problem. Each action schema gives rise to a set of ground actions obtained by replacing its parameters with objects of compatible types. Analogously, ground Boolean and numeric state variables are obtained by instantiating the arguments of predicates and functions with compatible objects. We refer the reader to \citet{FoxLong2003PDDL21} for the syntax and semantics of PDDL 2.1 and omit further details of the grounding process here.

In the lifted PDDL representation described above, the SNP restriction is slightly
more general syntactically. Numeric effects must be additive, i.e., expressed
through \texttt{increase} or \texttt{decrease}, but the amount of the update may
be a linear expression over \emph{static} numeric fluents, namely numeric fluents
that are not modified by any action in the domain. Since the values of such
fluents remain unchanged throughout plan execution, after grounding a problem
instance each such expression evaluates to a constant. Therefore, these effects
correspond precisely to constant increments or decrements in the grounded
representation defined above. All other problems satisfying the general
linearity restrictions are classified as LNP.

Consequently, although the competition input is specified in lifted PDDL, a plan consists of a sequence of ground action instances. Most planning systems operate on a fully grounded representation and therefore perform grounding, either internally or through a preprocessing component, before the main planning algorithm is run. This is not, however, a requirement: planners may instead retain the lifted representation and instantiate applicable actions during search (as explained in \citet{correa:24:liftedsurvay} for classical planning).

\subsection{Subtracks}
\label{sec:subtracks}

As in IPC-2023, the competition ran three subtracks, each rewarding a different
planning objective: the Agile, Satisficing and Optimal subtracks. Intuitively, Agile rewards finding a plan as quickly as possible, Satisficing rewards finding high-quality plans within a given time limit, and Optimal rewards finding provably optimal plans. More formally:    
\begin{description}[leftmargin=1.5em,style=nextline]
    \item[Agile.] Find a valid plan as quickly as possible, within a timeout of
    $5$ minutes. A plan solved in time $T$ (in seconds) scores
    $1 - \log(T)/\log(300)$, so that faster solutions score higher.
    \item[Satisficing.] Find high-quality plans within a timeout of $30$
    minutes. A plan of cost $C$ scores $C^\ast/C$, where $C^\ast$ is the best
    known cost for the instance.
For $C^\ast$, we considered the lowest cost achieved by any competing system.
    \item[Optimal.] Find and prove optimal plans within a timeout of $30$
    minutes. A task scores $1$ if solved optimally and $0$ otherwise.
\end{description}

In every subtrack each solved instance contributes a per-instance score in
$[0,1]$, and per-domain scores are the sum over the instances of a domain. With
$20$ instances per domain, a domain contributes at most $20$ points, so the full
$13$-domain benchmark is scored out of $260$ and the $6$-domain SNP fragment out
of $120$.

Following IPC-2023, each subtrack was evaluated both on the full benchmark of
$13$ domains and, separately, on the SNP fragment alone, restricted to the six
SNP domains. This lets planners that support only the simpler fragment be
compared on equal footing. We name the resulting subtracks by
objective and fragment: \textbf{Agile Overall}, \textbf{Satisficing Overall} and
\textbf{Optimal Overall} for the full benchmark, and \textbf{Agile SNP},
\textbf{Satisficing SNP} and \textbf{Optimal SNP} for the SNP fragment.

Experiments ran on an Intel Xeon Gold 6138 2.00\,GHz CPU with a memory limit of 8\,GB of RAM for all subtracks.

\subsection{Participants}
\label{sec:participants}

Ten teams entered the competition, each with one planning system, for a total of
$32$ distinct planners, contributed by $19$ authors across $11$ institutions: the
University of Genova, the University of Melbourne, RMIT University, Fondazione
Bruno Kessler, Link\"oping University, the Australian National University,
Heidelberg University, the Technion, Bar-Ilan University, Universidad Carlos III
de Madrid, and the University of Malta. \Cref{tab:participants} lists the teams,
which subtracks they entered, and how many planners they submitted.
The participating planners employ a diverse range of techniques, including heuristic search, satisfiability modulo theories (SMT), symbolic planning, and abstraction-based methods. The source code of all these planners can be found at \url{https://github.com/ipc2026-numeric}. Further details on individual systems are provided below.

\defcitealias{TEAM2_EA}{Cardellini et al.}

\begin{table}[htbp]
\centering
\normalsize
\setlength{\tabcolsep}{4pt}
\renewcommand{\arraystretch}{1.1}
\begin{NumericTableBox}
\begin{tabular}{rllccccccr}
\toprule
 & & & \multicolumn{3}{c}{SNP} & \multicolumn{3}{c}{Overall} & \\
\cmidrule(lr){4-6}\cmidrule(lr){7-9}
Team & System & Reference & agl & sat & opt & agl & sat & opt & \#planners \\
\midrule
2  & \textsc{Patty}          & (\citetalias{TEAM2_EA}, \citeyear{TEAM2_EA})
& \yes & \yes &      & \yes & \yes &      & 4 \\
3  & Panino                  & \cite{TEAM3_Panino}                 & \yes & \yes &      & \yes & \yes &      & 2 \\
4  & TamerLite               & \cite{TEAM4_TamerLite}              & \yes & \yes &      & \yes & \yes &      & 4 \\
5  & Tyr                     & \cite{TEAM5_TYR}                    & \yes & \yes & \yes & \yes & \yes & \yes & 6 \\
6  & nplanning               & \cite{TEAM6_EA}                     & \yes & \yes &      & \yes & \yes &      & 4 \\
7  & Count Downward          & \cite{TEAM7_CountDownward}          & \yes & \yes & \yes &      &      &      & 4 \\
8  & PlanForge               & \cite{TEAM8_PlanForge}              & \yes & \yes & \yes &      &      &      & 4 \\
9  & \textsc{PattyInt}       & \cite{TEAM9_PATTINT}                & \yes &      &      & \yes &      &      & 1 \\
11 & Count Downward Together & \cite{TEAM11_CountDownwardTogether} &      &      & \yes &      &      &      & 2 \\
12 & Tempest                 & \cite{TEAM12_TempestNumeric}        &      & \yes &      &      &      &      & 1 \\
\addlinespace
\midrule
\multicolumn{9}{r}{Total planners} & 32 \\
\bottomrule
\end{tabular}
\end{NumericTableBox}
\caption{Participating teams, their systems and references, the subtracks they entered, and the number of submitted planners. \yes{} marks the subtracks a team competed in.}
\label{tab:participants}
\end{table}

\paragraph{\textcolor{blue}{\textsc{Patty}}.}
\textsc{Patty}~\cite{TEAM2_EA} is a numeric planner based on planning as satisfiability~\cite{DBLP:conf/ecai/KautzS92} and \emph{Symbolic Pattern Planning} (SPP)~\cite{DBLP:conf/aaai/CardelliniGM24,DBLP:journals/ai/CardelliniGM26}.
It encodes symbolic action patterns as SMT formulas and applies them iteratively from intermediate states.
{The Agile planners, $\textsc{Patty}_{\textsc{b}}$ and $\textsc{Patty}_{\textsc{g}}$, implement the \emph{brave} and \emph{greedy} strategies, respectively.}
$\textsc{Patty}_{\textsc{b}}$ uses complete patterns and may restart from the initial state when progress stops, preserving completeness.
$\textsc{Patty}_{\textsc{g}}$ uses incomplete patterns focused on promising actions and continues from the current intermediate state~\cite{DBLP:conf/kr/CardelliniG25,DBLP:journals/corr/abs-2606-16329}.
Their Satisficing counterparts, $\textsc{Patty}_{\textsc{b}}^{\textsc{c}}$ and $\textsc{Patty}_{\textsc{g}}^{\textsc{c}}$, also simplify the first plan found by removing redundant actions~\cite{DBLP:conf/aips/MedC22}.

\paragraph{\textcolor{blue}{Panino}.}
Panino (PArtitioned NumerIc NOvelty)~\cite{TEAM3_Panino} is a numeric greedy best-first search planner built on the infrastructure of the Expressive Numeric Heuristic Search Planner (ENHSP), specifically JPDDLPLUS.
Search is guided by partitioned numeric novelty~\cite{DBLP:conf/ecai/LipovetzkyG12,DBLP:conf/aaai/LipovetzkyG17,RosaEtAl2026}, defined over Boolean achievement features and numeric distances to action preconditions and goals.
The partitions are induced by a numeric subgoaling heuristic~\cite{DBLP:conf/ijcai/ScalaHT16}. {The resulting planners use this heuristic as a first tie-breaker, the numeric subgoaling heuristic used for partitioning as a second tie-breaker, and a final tie-breaking strategy that depends on the planner. The Agile planner, Panino, breaks ties in favour of plans with higher cost, while the Satisficing planner, Panino-anytime, breaks ties in favour of plans with lower cost. In addition, Panino-anytime uses repeated cost-bounded restarts to iteratively improve plan quality}.

\paragraph{\textcolor{blue}{TamerLite}.}
TamerLite~\cite{TEAM4_TamerLite} is a heuristic search planner supporting both temporal and numeric planning.
It is a complete rewrite of the search techniques implemented in the temporal planner TAMER~\cite{DBLP:conf/aaai/ValentiniMC20}.
Only its numeric planners were evaluated in the numeric track.
It relies on Unified Planning for parsing, simplification, and grounding~\cite{DBLP:journals/softx/MicheliBRSVFRTBGIIKPSSS25}.
All submitted planners use a bounded priority queue and a Bloom filter for the closed set, limiting memory use at the cost of completeness.
For Agile, TamerLite-agl-1 uses greedy best-first search (GBFS) with numeric $h^{\mathrm{add}}$, while TamerLite-agl-2 uses the same heuristic with Weighted A$^\ast$ and $f(n)=0.2g(n)+0.8h(n)$ \cite{DBLP:journals/jair/ScalaHTR20}.
For Satisficing, TamerLite-sat-1 reuses the Weighted A$^\ast$ setup of TamerLite-agl-2, while TamerLite-sat-2 is an equal-time portfolio of Weighted A$^\ast$ and GBFS, both guided by numeric $h^{\mathrm{add}}$.

\paragraph{\textcolor{blue}{Tyr}.}
Tyr~\cite{TEAM5_TYR} provides ground and lifted planners for all three numeric subtracks.
The ground planners instantiate the task before search.
The lifted planners retain action schemata and generate state-dependent candidate bindings through substitution-consistency graphs extended with numeric precondition constraints; candidates are checked for applicability before successor construction~\cite{DBLP:conf/ecai/Stahlberg23,DBLP:journals/corr/abs-2511-00673}.
For Optimal, Tyr-opt-ground and Tyr-opt-lift use eager A$^\ast$ with the blind heuristic.
For Agile and Satisficing, all planners use lazy GBFS: Tyr-agl-ground and Tyr-sat-ground use goal counting, while Tyr-agl-lifted and Tyr-sat-lifted use an additive interval relaxed planning graph (RPG) heuristic evaluated over a relaxed Datalog program~\cite{DBLP:conf/ki/AldingerN17,DBLP:conf/aips/CorreaFPH21}.

\paragraph{\textcolor{blue}{nplanning}.}
nplanning~\cite{TEAM6_EA} is a forward state-space planner for LNP that combines numeric delete relaxation and subgoaling~\cite{DBLP:conf/ijcai/ScalaHT16,DBLP:journals/jair/ScalaHTR20}, width-based novelty~\cite{DBLP:conf/ecai/LipovetzkyG12,DBLP:conf/aaai/LipovetzkyG17}, and numeric state-dominance pruning~\cite{DBLP:conf/ijcai/Torralba015}.
nplanning-sat-1 runs a three-phase portfolio of GBFS variants and novelty search.
nplanning-sat-2 uses a similar cascade to find an initial plan, followed by bounded Weighted A$^\ast$ restarts to improve it~\cite{DBLP:conf/aips/RichterTR10}.
nplanning-agl-1 runs a novelty-first portfolio followed by dual-queue and plain GBFS, while nplanning-agl-2 uses dual-queue GBFS with preferred operators~\cite{DBLP:conf/aips/RichterH09}.

\paragraph{\textcolor{blue}{Count Downward}.}
For Optimal SNP, Count Downward~\cite{TEAM7_CountDownward} uses abstraction heuristics, specifically numeric pattern databases~\cite{gnad2025pdbs,fritzsche2026managing} and numeric domain abstractions built by counterexample-guided abstraction refinement (CEGAR)~\cite{fritzsche2026domain}.
Count Downward-opt-1 uses canonically combined collections of numeric pattern databases generated by hill climbing~\cite{haslum2007domain}, while Count Downward-opt-2 uses canonically combined domain abstractions refined by CEGAR~\cite{clarke2000counterexample,seipp2018counterexample}.
For Satisficing, Count Downward-sat runs lazy GBFS followed by lazy Weighted A$^\ast$ searches with decreasing weights; Count Downward-agl uses lazy GBFS for Agile.
Both are guided by an interval-relaxed $h^{\mathrm{FF}}$ heuristic with preferred operators~\cite{DBLP:journals/jair/HoffmannN01,DBLP:conf/ki/AldingerN17}.

\paragraph{\textcolor{blue}{Count Downward Together}.}
Count Downward Together~\cite{TEAM11_CountDownwardTogether} combines three admissible heuristics for Optimal SNP in sequential portfolios: numeric domain abstractions~\cite{fritzsche2026domain}, numeric pattern databases~\cite{gnad2025pdbs,fritzsche2026managing}, and numeric LM-cut~\cite{DBLP:journals/jair/KuroiwaSPCB22}.
Count Downward Together-opt-1 runs a sequential portfolio of three A$^\ast$ searches, one per heuristic, with equal time allocations.
Count Downward Together-opt-2 uses the same portfolio with symmetry-based pruning through orbit-space A$^\ast$ \cite{DBLP:conf/aips/Shleyfman0B23}.

\paragraph{\textcolor{blue}{PlanForge}.}
PlanForge~\cite{TEAM8_PlanForge} provides numeric LM-cut~\cite{DBLP:journals/jair/KuroiwaSPCB22}, canonical numeric domain abstractions built by CEGAR~\cite{fritzsche2026domain}, and a numeric relaxed-plan heuristic~\cite{DBLP:journals/jair/Hoffmann03}.
It canonicalises numeric values to avoid duplicate states and failed abstraction lookups caused by numerical round-off.
PlanForge-agl and PlanForge-sat use GBFS with the numeric relaxed-plan heuristic and preferred operators for Agile and Satisficing.
For Optimal, PlanForge-opt-1 is a two-stage A$^\ast$ portfolio that runs numeric LM-cut followed by domain abstractions, while PlanForge-opt-2 uses domain abstractions alone.

\paragraph{\textcolor{blue}{\textsc{PattyInt}}.}
\textsc{PattyInt}~\cite{TEAM9_PATTINT} extends Symbolic Pattern Planning~\cite{DBLP:conf/aaai/CardelliniGM24,DBLP:journals/ai/CardelliniGM26} to numeric tasks that admit compilation into integer form~\cite{DBLP:conf/aips/0001HJS23}.
It maps rational constants to integers and encodes bounded plan existence as SMT formulas over bit vectors~\cite{DBLP:conf/aips/ScalaRHT16,DBLP:conf/ijcai/BofillEV17}.
Its Agile planner, \textsc{PattyInt}, uses an asymptotic relaxed planning graph to order actions and derive reachability intervals~\cite{DBLP:conf/ijcai/ScalaHT16}, then uses Bitwuzla to solve encodings of increasing bound~\cite{DBLP:conf/cav/NiemetzPZ24}.

\paragraph{\textcolor{blue}{Tempest}.}
Tempest Numeric~\cite{TEAM12_TempestNumeric} is the numeric version of a temporal-numeric forward-search planning system; the submitted planner, Tempest, targets the Satisficing SNP subtrack.
It uses a numeric relaxed-plan heuristic~\cite{DBLP:journals/jair/Hoffmann03}, with interval-based reasoning for numeric effects, action multiplicities, and resource consumption~\cite{DBLP:conf/ecai/ScalaHTR16,DBLP:conf/aips/ColesFLS08}.
Search starts with Enforced Hill Climbing over helpful actions~\cite{DBLP:journals/jair/HoffmannN01} and, if this fails, falls back to complete A$^\ast$ using the same heuristic and action landmarks~\cite{DBLP:journals/jair/HoffmannPS04}.
Runs of repeated numeric actions may be grouped into macro steps and are expanded in the returned plan~\cite{DBLP:journals/jair/BoteaEMS05}.

\subsection{Domains}
\label{sec:domains}

The benchmark set consisted of $13$ domains, listed in \Cref{tab:domains}. Six of
them fall within the SNP fragment and form the basis of the SNP subtracks. The
remaining seven require the full LNP expressivity. Several domains are drawn from
the literature or from previous IPCs, while seven are novel to this edition, four
of which were contributed by the community through an open call for domains. The full benchmark suite is publicly available at \url{https://github.com/ipc2026-numeric/ipc2026-dataset}. We
briefly describe the novel and less standard domains below.

\begin{table}[htbp]
\centering
\setlength{\tabcolsep}{8pt}
\renewcommand{\arraystretch}{1.1}
\newcommand{\submitted}{\textcolor{blue}{$\star$}}
\begin{tabular}{lll}
\toprule
\textbf{Domain} & \textbf{Origin} & \textbf{SNP?}\\
\midrule
    \texttt{forestfire}        & From literature & \multirow{6}{*}{\textbf{Yes}} \\
\texttt{line-exchange-snp} & From literature & \\
\texttt{onlycraft}         & Inspired by literature & \\
\texttt{petri-net}         & From literature & \\
\texttt{settlers-snp}      & From literature & \\
\texttt{expedition}        & Previous IPC & \\
\midrule
\texttt{2048}              & Novel\submitted & \multirow{7}{*}{\textbf{No}} \\
\texttt{coins}             & Novel\submitted & \\
\texttt{factory-robot}     & Novel & \\
\texttt{gear-car}          & Novel & \\
\texttt{rainbowttles}      & Novel\submitted & \\
\texttt{sailing-wind}      & Novel & \\
\texttt{ztalloc-sum}       & Novel\submitted & \\
\bottomrule
\end{tabular}
\caption{Benchmark domains, their origin, and whether they belong to the Simple
Numeric Planning fragment. \textcolor{blue}{$\star$} marks novel domains
submitted through the community call.}
\label{tab:domains}
\end{table}

\begin{figure}
    \centering
    \includegraphics[width=\linewidth]{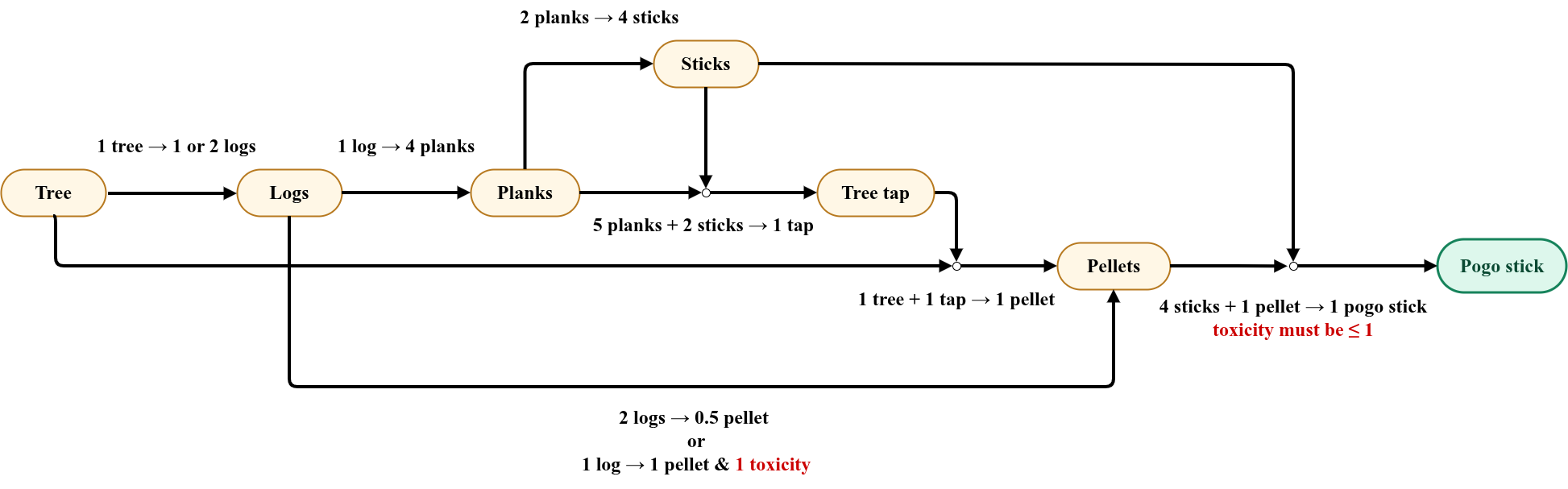}
    \caption{Resource-flow diagram for Onlycraft.}
    \label{fig:onlyflow}
\end{figure}

\paragraph{Onlycraft.} This SNP domain models the process of crafting a wooden pogo stick from trees and other materials in a Minecraft-inspired environment. It is a variant of the domain introduced by \citet{DBLP:conf/socs/BenyaminMSPS24} that abstracts away movement and navigation, focusing instead on the numeric aspects of crafting and resource management. The environment is represented as a set of cells, some of which contain trees. These trees are the primary source of the resources that the agent must gather and process to achieve its goal of crafting a specified number of pogo sticks. Producing a pogo stick requires two sticks, four planks, and one pellet. These materials must be obtained from other resources, as summarised in \Cref{fig:onlyflow}. Specifically, trees can be harvested for logs using two actions: \pddltxt{BREAK}, which produces one log, or \pddltxt{BREAK\_BRUTAL}, which produces two. Logs can then be processed into other materials: one log yields four planks, while two planks yield four sticks. Pellets can be produced with three different actions: \pddltxt{PLACE\_TREE\_TAP}, \pddltxt{SMELT\_PELLETS\_RAW} and \pddltxt{CRAFT\_SYNTHETIC\_PELLETS}. The first, \pddltxt{PLACE\_TREE\_TAP}, produces one pellet by placing a tap on a tree, which gets consumed, and a tap can be crafted using five planks and one stick. Instead, \pddltxt{SMELT\_PELLETS\_RAW} obtains half a pellet from two logs. Finally, \pddltxt{CRAFT\_SYNTHETIC\_PELLETS} yields one pellet using only one log, but also increases \pddltxt{(toxicity)} by one unit. Crafting a pogo stick has as precondition \pddltxt{(toxicity)} $\leq 1$, so only one pellet may be obtained this way. As mentioned, this domain does not model navigation: the agent can freely harvest and craft material from the map without having to change position. This domain features two sets of instances, one for the optimal subtrack and one for the suboptimal (Agile and Satisficing) subtracks. The difficulty of both sets of instances scales with the number of pogo sticks to be crafted and, consequently, with the number of required resource-harvesting and crafting actions. In the satisficing set, the goal increases from $1$ to $200$ pogo sticks and the number of cells from $9$ to $729$. Conversely, in the optimal set, the goal increases more gradually, from $1$ to $20$ pogo sticks, while the number of cells grows from $9$ to $81$.

\begin{figure}
    \centering
    \includegraphics[width=.6\linewidth]{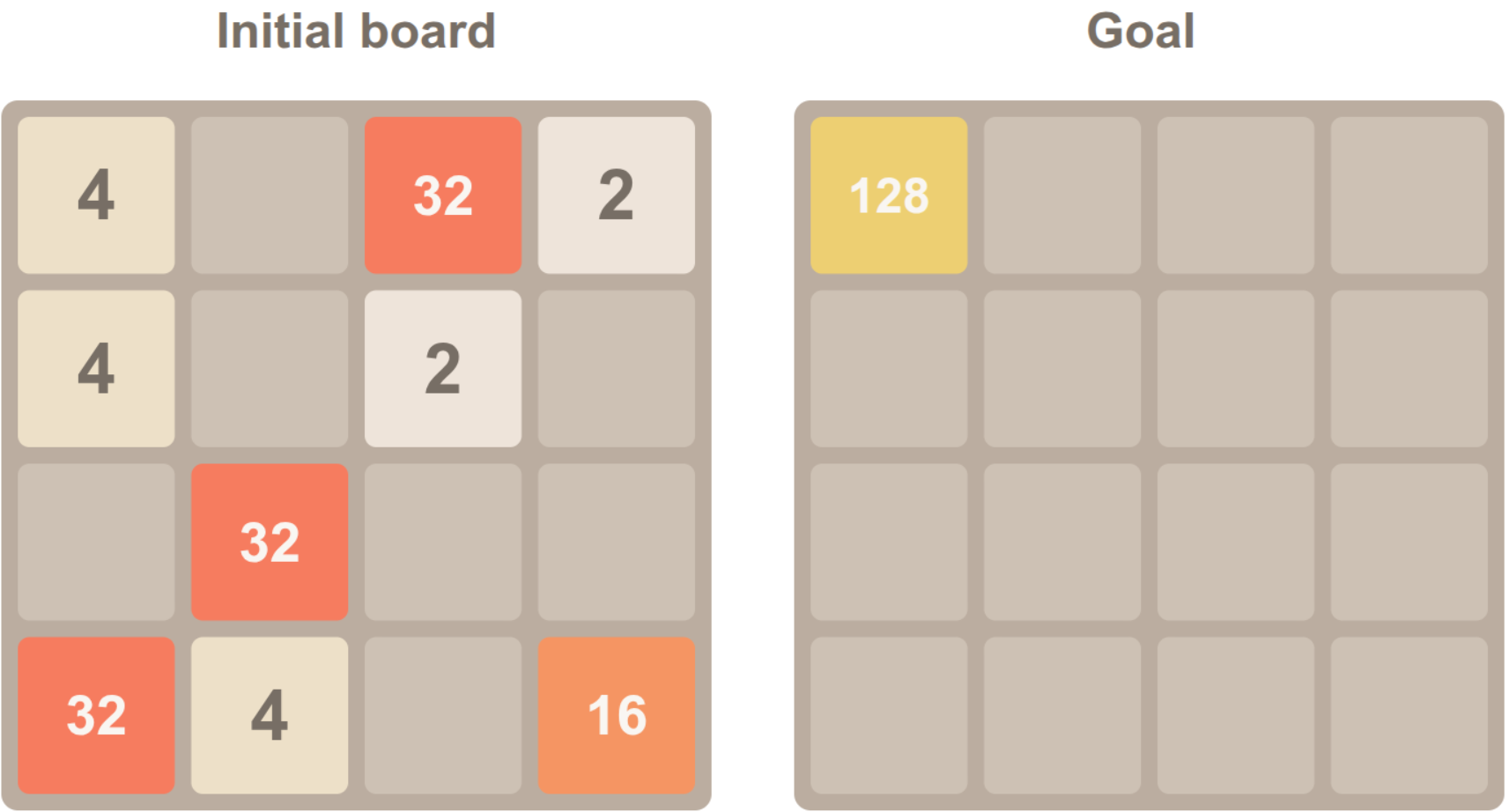}
    \caption{Initial and final configuration of a 2048 instance included in the dataset.}
    \label{fig:2048}
\end{figure}

\paragraph{2048.} A numeric planning model of the 2048 sliding-tile puzzle on a fixed $4\times4$ board. Our benchmark follows the deterministic variant of 2048 in which no new tiles are spawned; closely related generalisations of this problem are known to be NP-hard~\cite{DBLP:conf/fun/AbdelkaderAD16,DBLP:journals/tcs/LangermanU18}. For each tile \pddltxt{p}, the numeric fluent \pddltxt{(value p)} captures the value contained in \pddltxt{p}. Following the definition of the game, \pddltxt{(value p)} $= 2^k$ for some $k > 0$. In our representation, \pddltxt{(value p)} can also be $0$, indicating an empty tile. The objective is to obtain a target configuration starting from an initial one. \Cref{fig:2048} shows the initial and final configurations of a 2048 instance included in the competition. The domain includes two types of actions: \emph{control} actions and \emph{simulation} actions. Specifically, there are four control actions corresponding to making the move \emph{up}, \emph{down}, \emph{left}, or \emph{right} in the 2048 game. These actions make all tiles shift to the selected direction using the following logic. Each tile slides as far as it can in the selected direction until hitting the edge of the board or another tile. While shifting, two colliding tiles of the same value $v$ get merged into a tile of value $2 \cdot v$. For example, consider the two four-valued tiles in the upper left corner in the initial position reported in \Cref{fig:2048}. Moving \emph{up} would make two fours collide, and thus these tiles are merged into a tile of value $8$ positioned in the upper left corner of the board. Simulation actions apply the effect the chosen control action has on the board. Thus, plans for 2048 have the following structure: $\langle c_0, S_0, c_1, S_1, \ldots\rangle$ where $c_i$ is a control action and $S_i$ is a sequence of simulation actions. Intuitively, the simulation actions transfer and merge tile values to reproduce the board configuration resulting from the 2048 move corresponding to the control action. These operations require numeric assignments, so the domain is not SNP. Since the board size is fixed, all instances in the dataset contain the same number of state variables. The instances therefore differ only in their initial board configurations and target tile values. In every problem, the goal is to merge all tiles into a single tile in the upper-left corner, whose value ranges from $128$ to $8192$.

\paragraph{Coins.} This domain models a puzzle where the objective is to use different coins to reach a target value. There are five types of coins, with denominations of $1$, $2$, $3$, $5$, and $7$. The domain includes an action \pddltxt{addCoin(c)} for each type of coin \pddltxt{c}, whose effect is to add the corresponding denomination to the total value. The cost of a solution depends on how many times the same type of coin is used. Initially, using a denomination has a cost of $1$, and this cost increases by $1$ each time the same denomination is used. For example, executing \pddltxt{addCoin(c2)} ten times, where \pddltxt{c2} corresponds to the denomination $2$, results in a total value of $20$ and a cost of $\sum_{i=1}^{10} i = 55$. For this reason, finding any solution disregarding cost is easy, while finding solutions with low cost is hard. The domain includes additional actions and state variables that update the cost of \pddltxt{addCoin(c)} actions as they are executed. In particular, the state variable \pddltxt{(denomination-penalty c)} stores the current cost of using coin \pddltxt{c}. When executed, \pddltxt{addCoin(c)} transfers this value to \pddltxt{(penalty)} and sets a Boolean flag requiring the execution of one or more \pddltxt{update-penalty-x} actions.
Each \pddltxt{update-penalty-x} action transfers \pddltxt{x} units from \pddltxt{(penalty)} to the total cost. These actions must continue until \pddltxt{(penalty) = 0}. For example, \pddltxt{update-penalty-10} decreases \pddltxt{(penalty)} by $10$ units and incurs a cost of $10$. The domain includes \pddltxt{update-penalty-x} actions for all values of \pddltxt{x} from $1$ to $10000$. After this step, another \pddltxt{addCoin(c)} action can be executed, and the cycle repeats until the goal is reached. The domain uses a linear assignment to transfer the value of \pddltxt{(denomination-penalty c)} to \pddltxt{(penalty)}, making the domain not SNP. Finally, the instances scale based on the target value to be reached in the goal, which ranges from $29$ to $3000$.

\paragraph{Factory-robot.} This domain models a team of robots operating in a factory represented as a graph, where each vertex corresponds to a station. Stations represent areas in which robots can perform some work, and optionally provide specialised equipment for charging, cooling, or calibrating the robots. The status of a robot is captured by the following numeric state variables: \pddltxt{(energy r)}, \pddltxt{(workload r)}, \pddltxt{(temperature r)}, and \pddltxt{(production r)}. 
In addition, robots have different capacity, working cost, maximum temperature limits, and efficiency. The goal requires each robot to reach a certain workload and, optionally, to end below a certain temperature. Each robot can move from one station to the other consuming $5$ energy units, and only one robot can occupy a station at each time. Robots can perform several kinds of work, which increase the amount of workload. The \pddltxt{work} action consumes the robot's work cost in energy, increases workload by $1$, and increases temperature by $3$. Instead, \pddltxt{precision-work} increases workload by $5$ and temperature by $1$, but becomes unavailable once the robot hits a certain workload threshold. Both actions require the robot to be calibrated and satisfy certain energy and temperature constraints. The robot can also perform \pddltxt{turbo-work}, which increases workload by $10$, consumes $20$ energy, and increases temperature by $5$. It however requires the highest \pddltxt{(production r)} value, obtained by executing the \pddltxt{set-turbo} action, and makes the robot uncalibrated. Thus, the robot must execute \pddltxt{calibrate} at a station with calibration equipment before it can perform ordinary or precision work again. Finally, the \pddltxt{recharge} action restores a robot's energy to its capacity when it is at a charging station, and the \pddltxt{cool-down} action decreases its temperature based on the station's cooling power. The domain also includes actions to change the power-profile or overdrive the robot. These are either optional or have unreachable preconditions, and their presence is meant to increase the branching factor or challenge a planner's capability of performing reachability analysis. The domain's actions contain several numeric assignments and linear increase and decrease effects, making the domain not SNP. The instances scale by increasing the number of robots and stations, which range from $2$ to $12$ and from $5$ to $14$, respectively.

\paragraph{Gear-Car.} A novel domain obtained from a native PDDL+ model of a car. The PDDL+ model was compiled into numeric planning following the discretised translation by \citet{DBLP:conf/icaps/PercassiSV25}. This domain models a car travelling a specified distance while managing its velocity, acceleration, gear, and fuel consumption. The car has two gears, \pddltxt{g1} and \pddltxt{g2}. Its velocity, acceleration, and travelled distance are represented by the numeric fluents \pddltxt{(v)}, \pddltxt{(a)}, and \pddltxt{(d)}, respectively. The selected gear determines the admissible velocity and acceleration ranges, as well as the fuel consumed when driving. Driving is modelled using three actions: \pddltxt{drive\_aligned\_gear(g)}, \pddltxt{drive\_under\_gear(g)}, and \pddltxt{drive\_over\_gear(g)}. These can be executed depending on whether the car's velocity lies within, below, or above the velocity range associated with gear \pddltxt{g}. These actions consume gear-dependent amounts of fuel and update velocity and travelled distance according to the effects \pddltxt{(v)} $\gets$ \pddltxt{(v)} $+$ \pddltxt{(a)} and \pddltxt{(d)} $\gets$ \pddltxt{(d)} $+$ $2\cdot$\pddltxt{(v)} $+$ \pddltxt{(a)}. They also contribute to the total cost according to the fuel consumed. 
The actions \pddltxt{accelerate(g)} and \pddltxt{decelerate(g)} change acceleration by a fixed step, subject to global and gear-specific bounds; changing acceleration comes at no cost. Gear \pddltxt{g1} allows positive acceleration but has a lower maximum velocity and higher fuel consumption. Gear \pddltxt{g2}, whose maximum acceleration is zero, only allows deceleration, but enables higher velocities and generally lower fuel consumption. For example, the maximum velocity is $2$ in \pddltxt{g1} and $4$ in \pddltxt{g2}. Gear changes are performed by \pddltxt{gear\_up(from,to)} and \pddltxt{gear\_down(from,to)}. These actions require zero acceleration, switch the current gear, and incur unit cost. The car initially starts stationary in gear \pddltxt{g1}, and the goal requires travelling within a specified distance interval, returning to gear \pddltxt{g1}, and stopping with zero velocity and acceleration. For example, the smallest instance has a target distance interval of $\langle 50,52\rangle$ and an initial fuel supply of $200$ units. The instances scale primarily through increasingly larger target distances, reaching $\langle 2160,2162\rangle$ in the largest instance.

\begin{figure}
    \centering
    \includegraphics[width=0.5\linewidth]{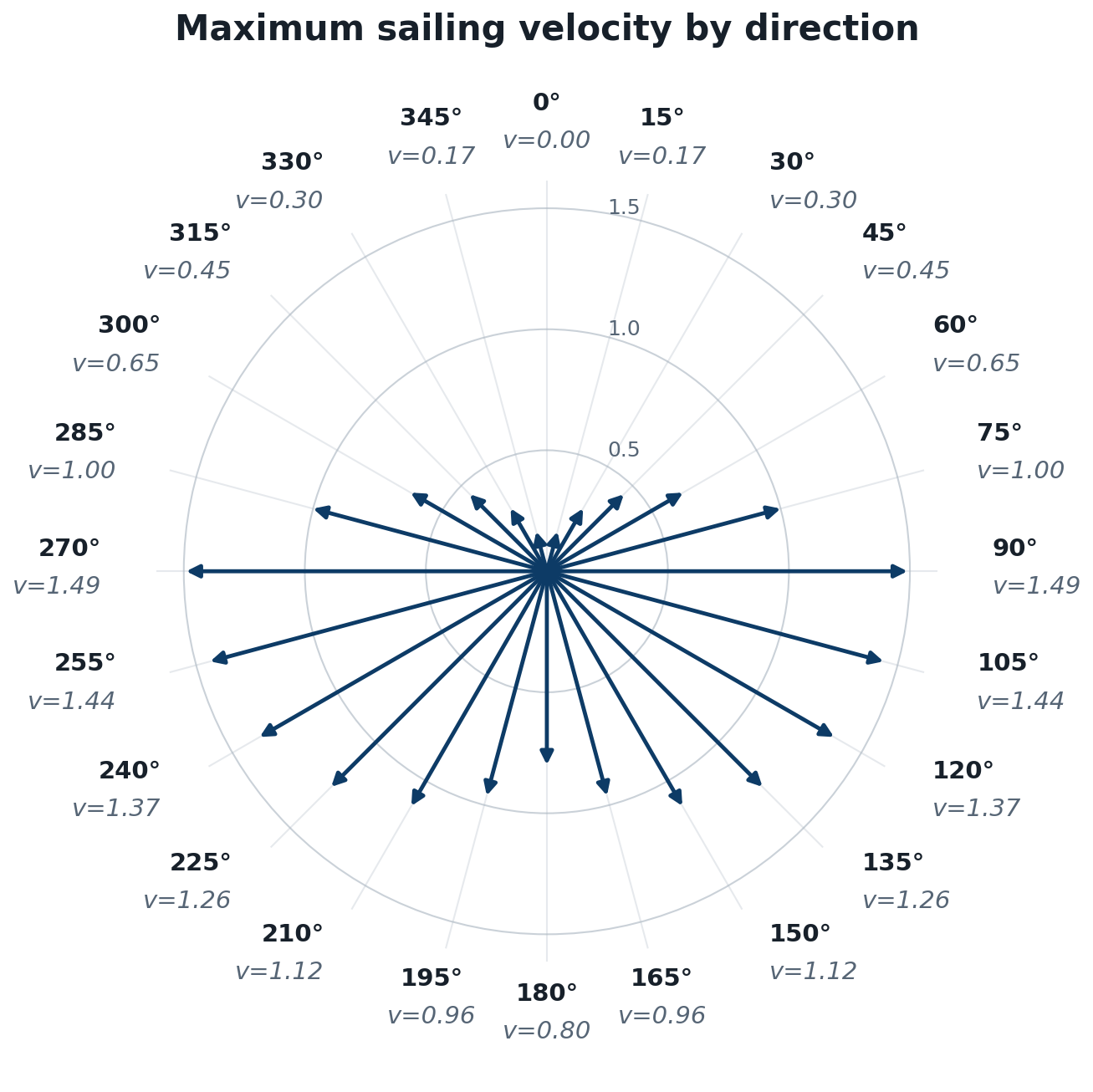}
    \caption{Maximum sailing velocity for each available sailing angle.}
    \label{fig:sailing}
\end{figure}

\paragraph{Sailing-wind.} This domain models a boat navigating in a two-dimensional plane to rescue people in the sea, and is inspired by the sailing domain introduced by \citet{DBLP:conf/ijcai/ScalaHT16}. The boat can move in the plane using a set of sailing actions and can adjust its sailing angle by $15^\circ$ at each step. For example, if the current sailing angle is $180^\circ$, then three different actions are available: \pddltxt{move\_180}, \pddltxt{move\_165}, and \pddltxt{move\_195}. Initially, the boat is oriented north, that is, with a sailing angle of $0^\circ$. Each sailing angle $\theta$ is associated with a maximum velocity $\pddltxt{v}_{\mathrm{max}}^{\mathrm{\theta}}$ that the boat can reach. These are summarised in the polar plot in \Cref{fig:sailing}. For example, sailing at $90^\circ$ allows reaching a maximum velocity of $1.49$ units. Each move action updates the boat's velocity using the equation $\pddltxt{v} \leftarrow (1-\pddltxt{r})\cdot \pddltxt{v}_{\mathrm{max}}^{\mathrm{\theta}} + \pddltxt{r} \cdot \pddltxt{v}$, where $\pddltxt{r} \in (0, 1)$. The repeated application of this assignment makes \pddltxt{v} converge to  $\pddltxt{v}_{\mathrm{max}}^{\mathrm{\theta}}$ in the limit. The constant $\pddltxt{r}$ controls convergence speed and is set to $0.9$ for all instances. For example, if initially $\pddltxt{v} = 0$ and $\pddltxt{v}_{\mathrm{max}}^{90^\circ} = 1.49$, executing the action \pddltxt{move\_90} three times will set the velocity $\pddltxt{v}$ to $0.404$. Executing the same action fifty times will set $\pddltxt{v}$ to $1.482$. In addition, note that sailing at $0^\circ$ will make the velocity $0$ in the limit. The position of the boat is captured using two variables \pddltxt{x} and \pddltxt{y}, which are updated by the actions based on velocity and direction. When sailing at angle $\theta$, the effects updating \pddltxt{x} and \pddltxt{y} are $\pddltxt{x} \gets \pddltxt{x} + \pddltxt{v} \cdot \sin(\theta)$ and $\pddltxt{y} \gets \pddltxt{y} + \pddltxt{v} \cdot \cos(\theta)$. For the action \pddltxt{move\_90} the two terms $\sin(\theta)$ and $\cos(\theta)$ will thus be replaced by $1$ and $0$, respectively, making the boat move to the right by $\pddltxt{v}$ units. The goal is to save all people. A person \pddltxt{p} is positioned at coordinates \pddltxt{x(p)} and \pddltxt{y(p)}. To save person \pddltxt{p}, the boat's coordinates must be within $15$ units of \pddltxt{p}'s coordinates. In addition, the boat's velocity must be lower than $0.1$. Once these conditions are met, the \pddltxt{save\_person} action becomes available, saving the person. Note that the boat can slow below $0.1$ only by moving north. The domain is not SNP because of the boat's complex dynamics encoded in the effects. Our dataset includes two separate sets of instances for the suboptimal (i.e., Agile and Satisficing) and Optimal subtracks. The suboptimal instances contain one or two people to be rescued, placed at different positions on a circle with an approximate radius of $100$, centred at the boat’s initial position (\pddltxt{x}, \pddltxt{y}) $=(0,0)$. In contrast, the optimal instances are much smaller and contain only one person. The person’s coordinates range from $(5,15.5)$ in the smallest instance to $(12.6,23.1)$ in the largest. Consequently, the boat is required to travel a substantially shorter distance in the optimal instances than in the suboptimal ones.

\begin{figure}
    \centering
    \includegraphics[width=\linewidth]{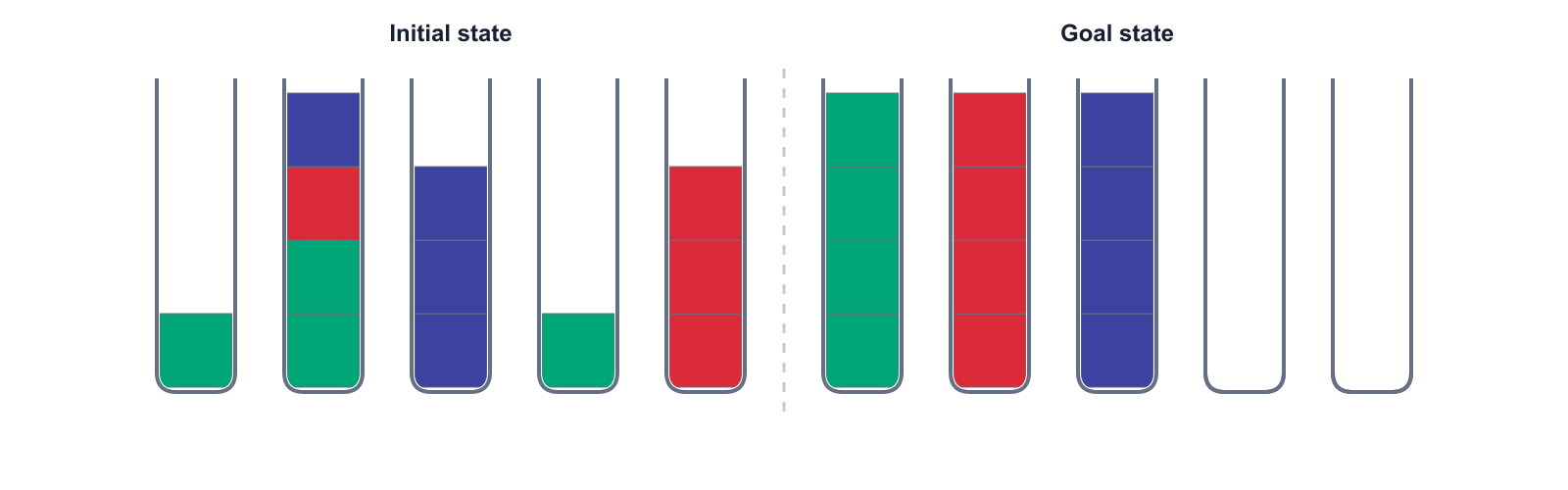}
    \caption{Initial and final configuration of a Rainbowttles instance.}
    \label{fig:rainbowttles}
\end{figure}
\paragraph{Rainbowttles.} This domain models a colour-sorting puzzle in which coloured segments are arranged in bottles, and the objective is to obtain bottles of uniform colour by pouring liquid from one bottle to the other. \Cref{fig:rainbowttles} shows the initial and final configuration of an instance in our dataset. This domain is inspired by closely related water-sorting puzzles, for which deciding solvability is NP-complete, even with only two colours, and finding a shortest solution is NP-hard~\cite{DBLP:journals/tcs/ItoKMOSSUUYY23}.
A bottle \pddltxt{b} has a maximum \pddltxt{(bottle-capacity)}, and the variables \pddltxt{(colour-segments b c)} and  \pddltxt{(segments-filled b)} record the number of segments of colour \pddltxt{c} in the bottle and the total number of filled segments in the bottle. Additional Boolean variables are included to record the colour currently on the top of the bottle and which colour is above another. A colour can be transferred from one bottle to another using the action \pddltxt{pour(b1, c1, c2, b2)}, which transfers all segments of the uppermost colour \pddltxt{c} from bottle \pddltxt{b1} to a bottle \pddltxt{b2} whose uppermost colour is also \pddltxt{c}. In this case, \pddltxt{c1} is the colour below \pddltxt{c}, which after the action becomes the new uppermost colour in \pddltxt{b1}. In addition, the action can be executed only when the receiving bottle has enough capacity to accommodate the new colour. The domain also includes a similar action, \pddltxt{pour-to-empty-bottle}, to transfer a colour to an empty bottle. Finally, bottles can be closed when empty or when completely filled with a uniform colour. Once closed, a bottle cannot transfer or receive liquid and cannot be opened again. The goal requires all bottles to become closed. The pour actions include assignments and linear increase and decrease effects, making the domain not SNP. This domain includes two sets of instances, corresponding to the Optimal and suboptimal subtracks. Problem size is primarily determined by the number of bottles and colours. The instances for the Optimal subtrack contain between $5$ and $9$ bottles and between $3$ and $6$ colours, whereas those for the suboptimal subtracks contain between $7$ and $24$ bottles and between $5$ and $10$ colours.

\paragraph{Ztalloc-sum.}  This domain is inspired by the inverse formulation of the Collatz conjecture. The Collatz function maps a positive integer $x$ to $x/2$ if $x$ is even, and to $3\cdot x+1$ otherwise. The conjecture states that the repeated application of this function to any positive integer $x$ eventually makes $x = 1$. The inverse formulation states that, starting from $1$, all positive integers can be generated by applying the inverse Collatz steps. That is, setting $x = 1$ initially, we can reach any positive integer by repeatedly applying the operation $x \gets x \cdot 2$ or
$x \gets (x-1)/3$. For example, the goal $x = 10$ requires doubling $x$ four consecutive times to reach $x = 16$, then subtracting $1$ and dividing by $3$ to reach $x = 5$, and doubling one last time to achieve $x = 10$. This domain considers a variation of this problem with $n$ variables $x_1,\dots,x_n$ all initialised to $1$. The goal is to achieve $\sum_{i=1}^{n} x_i = t$, for some target value $t$, by applying the two inverse Collatz operations to any of the variables. The domain uses the variable \pddltxt{(value x)} to capture the value of \pddltxt{x} and one action \pddltxt{double(x)} to double the value \pddltxt{x}. The other operation, i.e., subtracting $1$ and dividing by $3$, is modelled using a sequence of actions to ensure that only \emph{integer division} is applied. Specifically, the operation starts with the action \pddltxt{m1d3-start(x)}, which decreases \pddltxt{x} by 1, and is followed by \pddltxt{m1d3-copy-reset(x)} which initialises the variables \pddltxt{(work-value x)} and \pddltxt{(value x)}. The former captures the value that needs to be divided and is set to the current value of \pddltxt{x}, while the latter is set to $0$ and will capture the value of \pddltxt{x} after division. The action \pddltxt{m1d3-div-step(x)} then subtracts $3$ from \pddltxt{(work-value x)} and increments \pddltxt{(value x)} by $1$. This action is repeated until \pddltxt{(work-value x)} reaches $0$, after which \pddltxt{m1d3-finish(x)} closes the sequence and allows other actions to be executed again. After this step, \pddltxt{(value x)} correctly captures the value of \pddltxt{x} after division. Note that starting this chain of actions for a number that cannot be divided by $3$ will result in dead-end states. The domain is not SNP, as linear effects are required to perform the two inverse Collatz steps. The instances scale in size by increasing the number of variables $x_1,\dots,x_n$ and the target value $t$ to be reached. The smallest instance includes three variables and sets $t = 187$, while the largest instance includes six variables and sets $t = 12347$.

\subsection{Results}

We present the results in two parts.
\Cref{sec:overall} reports the SNP+LNP subtracks, which cover all $13$ domains of the benchmark, while \Cref{sec:snp} reports the SNP subtracks, restricted to the six SNP domains.
For the Agile and Satisficing subtracks, two non-competing ENHSP baselines are also included, namely \enhsptwentyfive~\cite{DBLP:conf/icaps/ScalaB25} and ENHSP P$(3h||3n)$~\cite{DBLP:conf/socs/ChenT24}, denoted below as \enhspSOCS, where N stands for novelty and M for multiple queues.
In the Satisficing subtrack, \enhsptwentyfive-anytime was run in anytime mode, tightening the bound on $g$ after each iteration based on the cost of the incumbent solution.
The \enhspSOCS~baseline was used for both Agile and Satisficing, but for the latter without anytime restarts, since anytime mode is not robustly supported.
For the Optimal subtrack, two A$^\ast$ baselines are included, based on $\hblindheuristic$, which always returns zero, and $\hmaxheuristic$.
\Cref{tab:numeric-podio} summarises the top-ranked planners in all numeric subtracks.

\begin{table}[htbp]
\NumericTableSetup
\begin{NumericTableBox}
\rowcolors{2}{gray!10}{white}
\begin{tabular}{llll}
\toprule
Subtrack (max score) & First & Second & Third \\
\midrule
Agile SNP+LNP ($260$) & Panino ($100.59$) & nplanning-agl-1 ($73.54$) & Tyr-agl-ground ($69.00$) \\
Satisficing SNP+LNP ($260$) & Panino-anytime ($177.86$) & nplanning-sat-2 ($110.65$) & TamerLite-sat-2 ($93.66$) \\
Optimal SNP+LNP ($260$) & Tyr-opt-ground ($83$) & Tyr-opt-lift ($71$) & -- \\
Agile SNP ($120$) & Count Down.-agl ($65.27$) & PlanForge-agl ($46.53$) & Panino ($41.98$) \\
Satisficing SNP ($120$) & Count Down.-sat ($77.01$) & Panino-anytime ($62.83$) & $\textsc{Patty}_{\textsc{b}}^{\textsc{c}}$ ($57.34$) \\
Optimal SNP ($120$) & Count Down. Tog.-opt-2 ($45$) & \begin{tabular}{@{}l@{}}Count Down. Tog.-opt-1 ($35$)\\PlanForge-opt-2 ($35$)\end{tabular} & Count Down.-opt-1 ($34$) \\
\bottomrule
\end{tabular}
\end{NumericTableBox}
\caption{Top-ranked planners in the numeric subtracks. Scores are IPC scores for Agile and Satisficing, and coverage for Optimal.}
\label{tab:numeric-podio}
\end{table}

\subsubsection{SNP+LNP Results}\label{sec:overall}

\paragraph{Agile SNP+LNP Subtrack}

\begin{figure}[t]
  \centering
  \includegraphics[width=\linewidth]{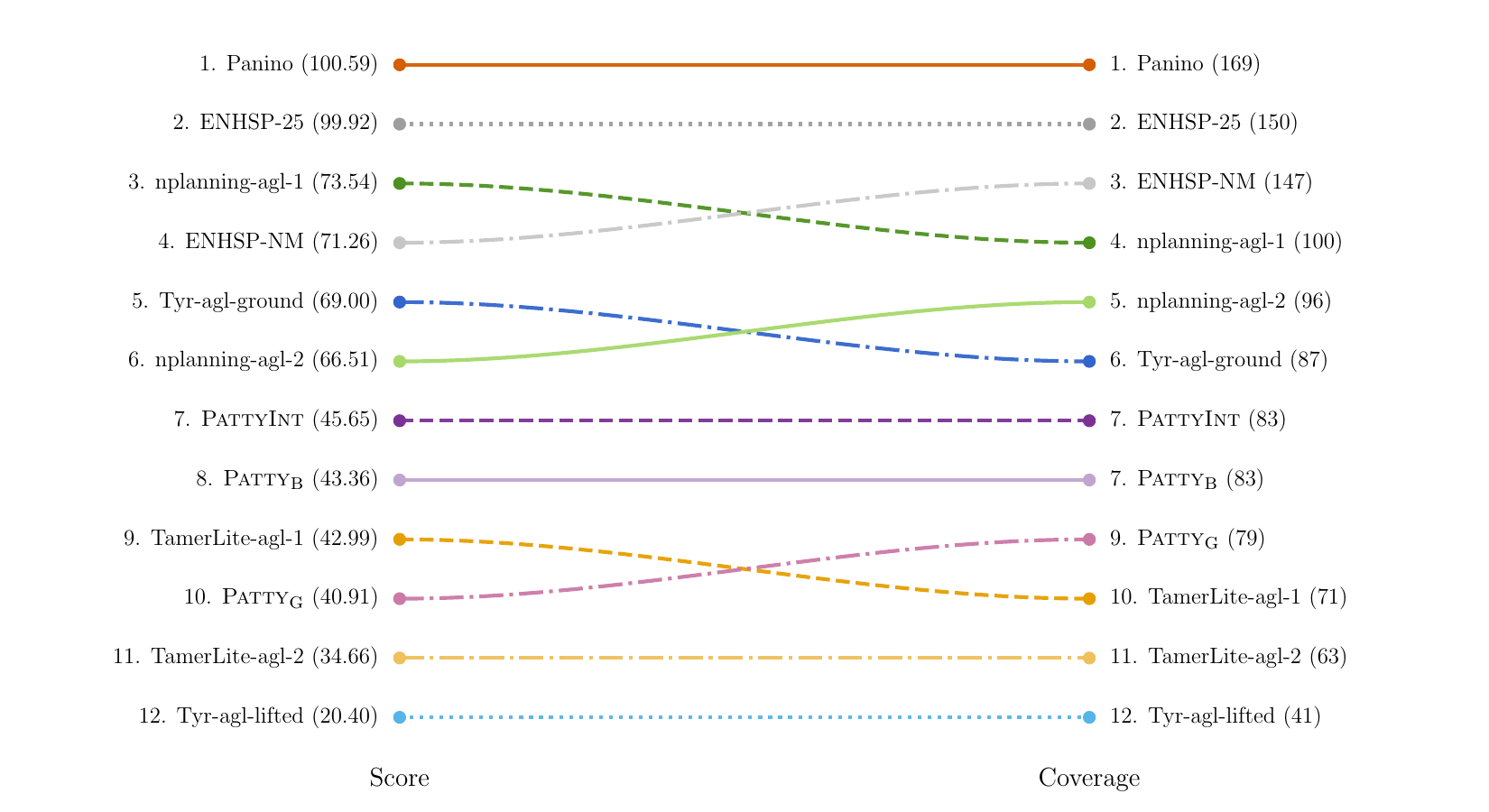}
  \caption{Agile SNP+LNP: ranking comparison between IPC score and coverage.}
  \label{fig:overall-agile-rank-comparison}
\end{figure}

\Cref{tab:overall-agile} reports the scores aggregated per domain for the Agile SNP+LNP subtrack, with planners ordered by decreasing score.
\textbf{Panino} led the Agile SNP+LNP ranking with a total score of $100.59/260$, narrowly exceeding the \enhsptwentyfive\ baseline ($99.92$).
The next planners in the ranking, at some distance, were nplanning-agl-1
($73.54$) and Tyr-agl-ground ($69.00$).
Panino achieved the best scores on several LNP domains
(\texttt{coins}, \texttt{factory-robot},
\texttt{sailing-wind}, and \texttt{ztalloc-sum})
and solves more instances overall than \enhsptwentyfive\ ($169$ versus $150$). On the harder instances solved by both planners, \enhsptwentyfive\ is more often faster ($82$ cases versus $49$ for Panino), explaining the reduced gap.
nplanning-agl-1 gives a related example. It scores slightly above \enhspSOCS\ despite solving $47$ fewer instances ($100$ versus $147$), indicating that its solved instances are found quickly.
\Cref{fig:overall-agile-rank-comparison} relates these score differences to coverage.
On \texttt{2048}, Tyr-agl-ground reaches the maximum score, while most other
planners solve few instances or none.
Inspection of the logs shows that, for some planners, most of the runtime on this domain is spent in preprocessing. 
Besides this, Tyr-agl-ground obtains the best scores on \texttt{rainbowttles}
and \texttt{expedition}.
\texttt{expedition}, \texttt{sailing-wind-sat}, and \texttt{settlers-snp} turn out to be harder Agile domains, with low scores for all planners. The union of instances solved across all planners gives coverage of $7$, $10$, and $11$ out of $20$, respectively.
On the SNP domains, the \textsc{Patty} family is strongest in several cases.
\textsc{PattyInt} obtains the best score on \texttt{line-exchange-snp}; on \texttt{petri-net} and \texttt{settlers-snp}, the best scores are obtained by $\textsc{Patty}_{\textsc{b}}$.
On these domains, the best \textsc{Patty} planners reach full coverage on \texttt{line-exchange-snp} and \texttt{petri-net}, and solve $11$ out of $20$ instances on \texttt{settlers-snp}. The corresponding runner-up coverage is $12$ out of $20$ for Tyr-agl-ground and nplanning-agl-1 on \texttt{line-exchange-snp}, $5$ out of $20$ for nplanning-agl-1 on \texttt{petri-net}, and $6$ out of $20$ for Panino on \texttt{settlers-snp}.

\begin{figure}[!htbp]
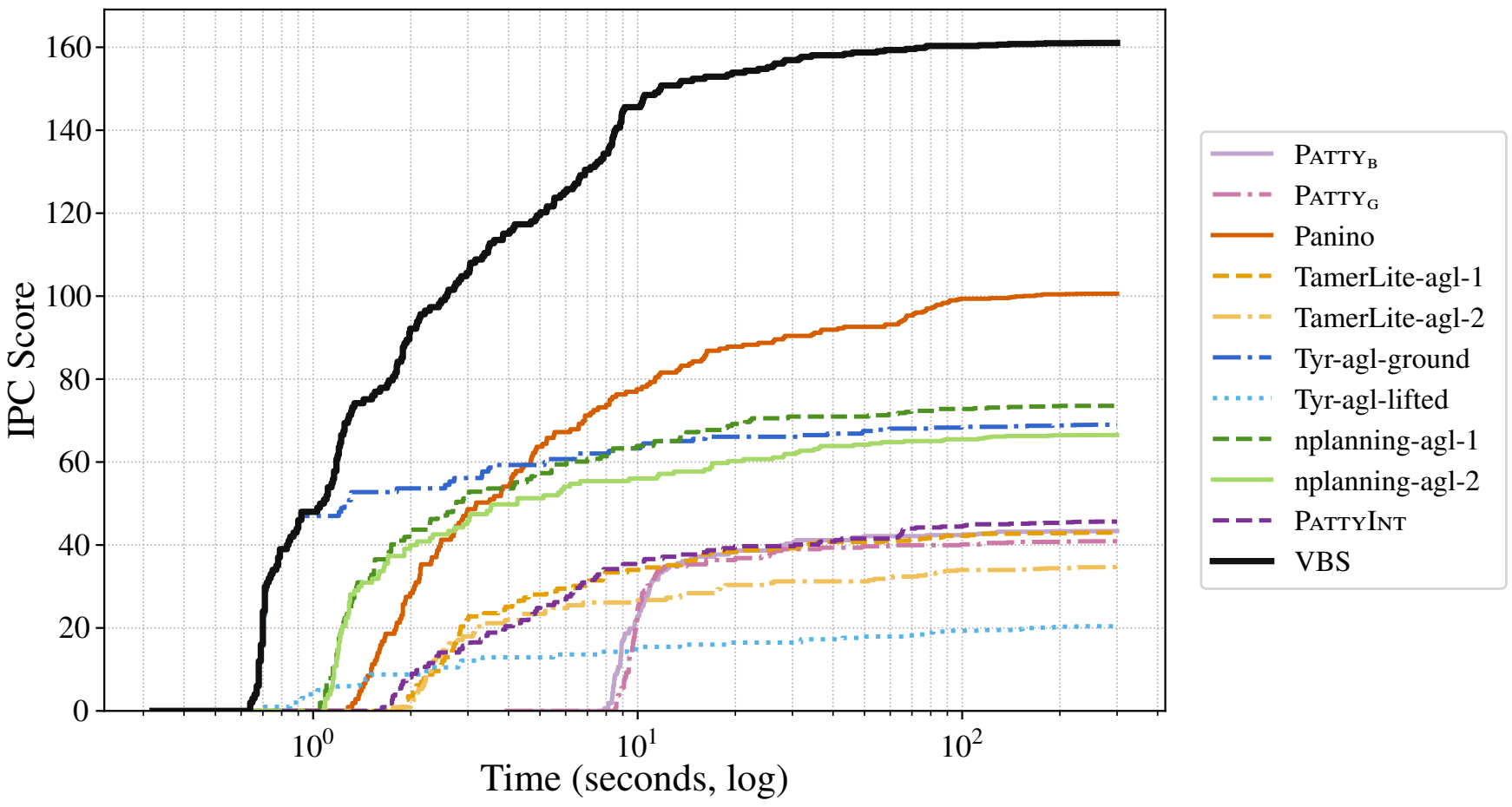

    \centering
    \resizebox{\linewidth}{!}{\begingroup \makeatletter 
\makeatother \endgroup  }
    \caption{Agile SNP+LNP: IPC score over time, including the virtual best solver (VBS), which takes the best result of any planner on each instance.}
    \label{fig:IPCoverTime_AGILE_ALL}
\end{figure}

\Cref{fig:IPCoverTime_AGILE_ALL} reports IPC score over time, including the Virtual Best Solver (VBS) that selects the best result per instance among the planners in the corresponding evaluation (excluding baselines).
The VBS reaches $161.05$, about $60\%$ above Panino ($100.59$).

\begin{table}[htbp]
\NumericTableSetup
\begin{NumericTableBox}
\rowcolors{2}{gray!10}{white}
\begin{tabular}{lrrrrrrrrrrrrrr}
\toprule
Planner & \rotatebox{90}{\texttt{expedition}} & \rotatebox{90}{\texttt{forestfire}} & \rotatebox{90}{\texttt{line-ex.-snp}} & \rotatebox{90}{\texttt{onlycraft-sat}} & \rotatebox{90}{\texttt{petri-net}} & \rotatebox{90}{\texttt{settlers-snp}} & \rotatebox{90}{\texttt{2048}} & \rotatebox{90}{\texttt{coins}} & \rotatebox{90}{\texttt{factory-robot}} & \rotatebox{90}{\texttt{gear-car}} & \rotatebox{90}{\texttt{rainbowttles-sat}} & \rotatebox{90}{\texttt{sailing-wind-sat}} & \rotatebox{90}{\texttt{ztalloc-sum}} & $\Sigma$ \\
\midrule
Panino\goldmedal & 1.27 & 15.60 & 7.11 & 11.94 & 3.45 & 2.62 & 4.90 & \textbf{17.74} & \textbf{8.54} & 1.71 & 6.64 & \textbf{6.26} & \textbf{12.83} & 100.59 \\
\rowcolor{red!10} \textcolor{red}{\enhsptwentyfive} & 0.97 & \textbf{16.34} & 7.16 & \textbf{13.50} & 10.91 & 2.88 & 3.38 & 17.71 & 5.25 & 3.47 & 5.02 & 4.12 & 9.20 & 99.92 \\
nplanning-agl-1 \silvermedal & 2.37 & 12.95 & 6.77 & 3.14 & 3.60 & 0.72 & 0.00 & 17.66 & 2.13 & 8.44 & 4.20 & 1.67 & 9.88 & 73.54 \\
\rowcolor{blue!10} \textcolor{blue}{\enhspSOCS} & 2.44 & 12.34 & 8.53 & 5.54 & 0.00 & 0.38 & 1.37 & 11.92 & 4.27 & \textbf{10.03} & 4.39 & 0.39 & 9.65 & 71.26 \\
Tyr-agl-ground \bronzemedal & \textbf{5.54} & 14.86 & 6.94 & 1.71 & 0.09 & 0.14 & \textbf{20.00} & 4.77 & 2.02 & 0.00 & \textbf{12.93} & 0.00 & 0.00 & 69.00 \\
nplanning-agl-2 & 2.31 & 13.89 & 6.90 & 2.72 & 3.03 & 0.18 & 0.00 & 15.78 & 1.92 & 3.72 & 4.07 & 1.78 & 10.20 & 66.51 \\
\textsc{PattyInt} & 1.81 & 5.22 & \textbf{14.73} & 13.48 & 2.36 & 0.00 & 0.00 & 3.77 & 2.52 & 1.76 & 0.00 & 0.00 & 0.00 & 45.65 \\
$\textsc{Patty}_{\textsc{b}}$ & 1.60 & 3.68 & 11.68 & 7.64 & \textbf{12.45} & \textbf{3.00} & 0.00 & 0.00 & 3.30 & 0.00 & 0.00 & 0.00 & 0.00 & 43.36 \\
TamerLite-agl-1 & 1.46 & 0.55 & 4.35 & 7.00 & 0.03 & 1.16 & 0.00 & 14.38 & 3.25 & 0.00 & 1.85 & 0.00 & 8.96 & 42.99 \\
$\textsc{Patty}_{\textsc{g}}$ & 1.01 & 4.20 & 11.95 & 8.10 & 12.15 & 2.45 & 0.00 & 0.00 & 0.99 & 0.00 & 0.00 & 0.00 & 0.07 & 40.91 \\
TamerLite-agl-2 & 2.74 & 5.81 & 3.63 & 2.14 & 0.00 & 1.11 & 0.00 & 4.07 & 3.21 & 0.60 & 2.15 & 0.00 & 9.20 & 34.66 \\
Tyr-agl-lifted & 0.04 & 0.39 & 2.99 & 1.00 & 0.00 & 0.82 & 2.06 & 2.92 & 1.99 & 0.00 & 8.18 & 0.00 & 0.00 & 20.40 \\
\bottomrule
\end{tabular}
\end{NumericTableBox}
\caption{Agile SNP+LNP: per-domain and total IPC scores. ENHSP baselines are shaded.}
\label{tab:overall-agile}
\end{table}

\begin{figure}[t]
  \centering
  \includegraphics[width=\linewidth]{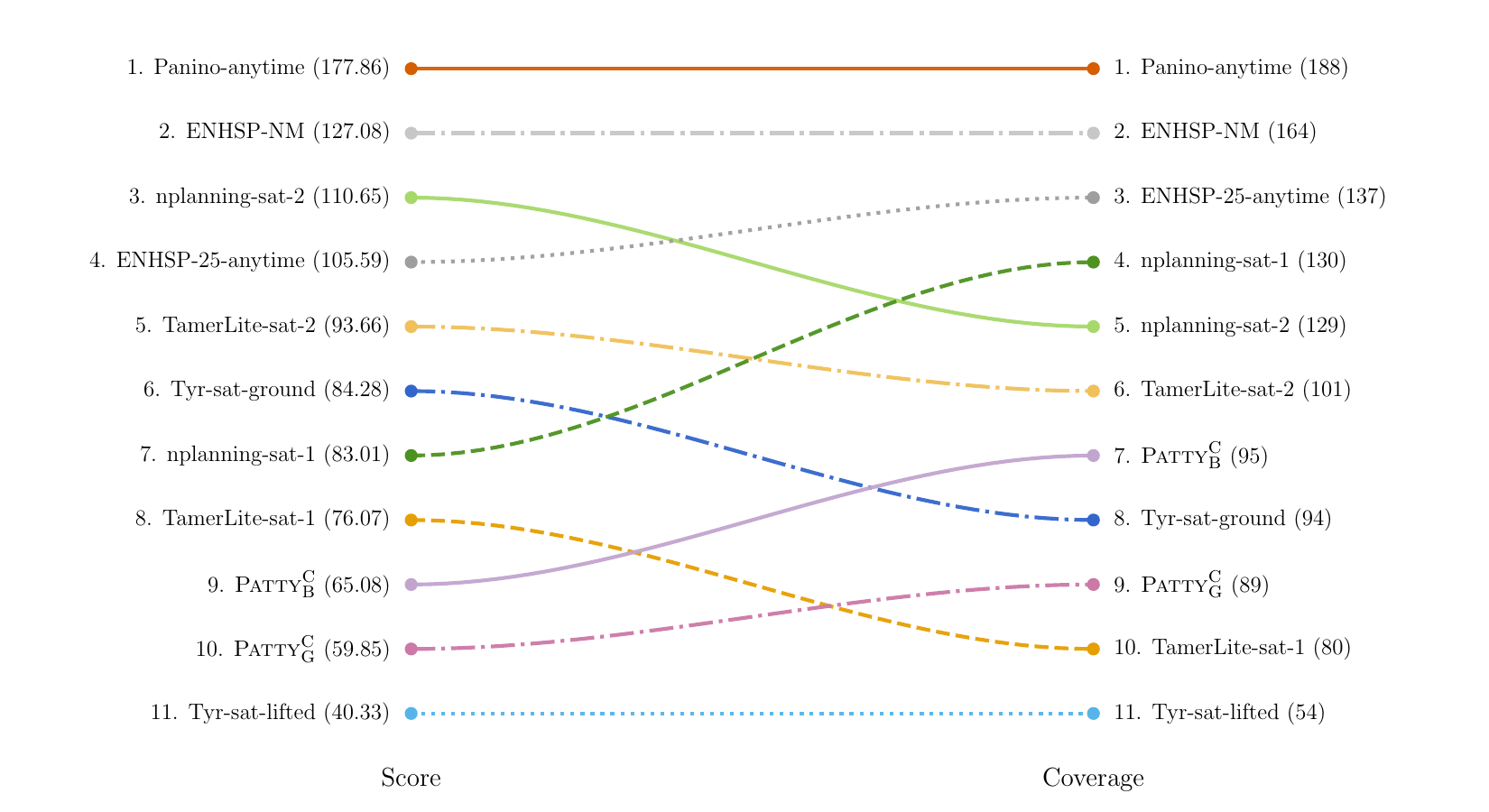}
  \caption{Satisficing SNP+LNP: ranking comparison between IPC score and coverage.}
  \label{fig:overall-sat-rank-comparison}
\end{figure}

\paragraph{Satisficing SNP+LNP Subtrack}
\Cref{tab:overall-sat} reports the scores aggregated per domain for the Satisficing SNP+LNP subtrack, with planners ordered by decreasing score.
\textbf{Panino-anytime} led the ranking with a total score of $177.86/260$.
The following planners, by a large margin, were nplanning-sat-2 ($110.65$) and TamerLite-sat-2 ($93.66$), while the strongest baseline was \enhspSOCS\ ($127.08$).
Panino-anytime achieved the best scores on several domains, including \texttt{2048}, \texttt{coins}, \texttt{factory-robot}, \texttt{onlycraft-sat}, \texttt{settlers-snp}, and \texttt{ztalloc-sum}.
Compared with Agile, the longer cutoff changes \texttt{2048}: five planners solve all $20$ instances, and Panino-anytime reaches the best cost on all of them.
Panino-anytime combines the largest coverage with good plan quality on shared instances.
Compared with runner-up nplanning-sat-2, it solves more instances ($188$ versus $129$) and returns lower-cost plans on $58$ of the $127$ shared solved instances, compared with $29$ for nplanning-sat-2 and $40$ ties.
The high score of \enhspSOCS\ is mostly a coverage effect ($164$ solved instances), since this baseline returns a single solution without anytime refinement.
TamerLite-sat-2 and Tyr-sat-ground also rank higher by IPC score than by coverage. 
For TamerLite-sat-2, the quality of the returned plans is enough to lift it from sixth place by coverage to third place by IPC score.
\Cref{fig:overall-sat-rank-comparison} relates these score differences to coverage.
\texttt{expedition} and \texttt{sailing-wind-sat} turn out to be hard Satisficing domains even with the longer cutoff, with the union of solved instances giving coverage of $8$ and $10$ out of $20$, respectively.
\texttt{settlers-snp} remains difficult in the Satisficing SNP+LNP subtrack, and no planner dominates both coverage and score.
$\textsc{Patty}_{\textsc{b}}^{\textsc{c}}$ gives the best coverage result, solving $15$ out of $20$ instances.
Panino-anytime solves fewer instances ($9$ out of $20$), but obtains the best domain score ($8.70$).
Tyr-sat-ground obtains the best scores on \texttt{expedition}, \texttt{forestfire}, and \texttt{rainbowttles}. 
On \texttt{expedition} and \texttt{rainbowttles} this also corresponds to the highest coverage, while on \texttt{forestfire} several planners solve all instances and the difference is mainly in plan cost.
Among the SNP domains, $\textsc{Patty}_{\textsc{b}}^{\textsc{c}}$ reaches the maximum score and full coverage on \texttt{line-exchange-snp}; the advantage persists under the longer cutoff, with Panino-anytime as runner-up at $15$ out of $20$ coverage.

Since some planner logs do not report plan--time pairs, we report only the final VBS score, obtained by selecting the lowest-cost plan per instance.
The VBS reaches $215.49$, about $21\%$ above Panino-anytime.

\begin{table}[htbp]
\NumericTableSetup
\begin{NumericTableBox}
\rowcolors{2}{gray!10}{white}
\begin{tabular}{lrrrrrrrrrrrrrr}
\toprule
Planner & \rotatebox{90}{\texttt{expedition}} & \rotatebox{90}{\texttt{forestfire}} & \rotatebox{90}{\texttt{line-ex.-snp}} & \rotatebox{90}{\texttt{onlycraft-sat}} & \rotatebox{90}{\texttt{petri-net}} & \rotatebox{90}{\texttt{settlers-snp}} & \rotatebox{90}{\texttt{2048}} & \rotatebox{90}{\texttt{coins}} & \rotatebox{90}{\texttt{factory-robot}} & \rotatebox{90}{\texttt{gear-car}} & \rotatebox{90}{\texttt{rainbowttles-sat}} & \rotatebox{90}{\texttt{sailing-wind-sat}} & \rotatebox{90}{\texttt{ztalloc-sum}} & $\Sigma$ \\
\midrule
Panino-anytime \goldmedal & 2.16 & 15.95 & 13.87 & \textbf{18.45} & 3.70 & \textbf{8.70} & \textbf{20.00} & \textbf{18.57} & \textbf{17.93} & 15.72 & 13.71 & \textbf{9.09} & \textbf{20.00} & 177.86 \\
\rowcolor{blue!10} \textcolor{blue}{\enhspSOCS} & 2.84 & 11.00 & 12.70 & 11.26 & 0.00 & 0.97 & 15.28 & 17.28 & 12.70 & \textbf{19.10} & 11.60 & 1.69 & 10.66 & 127.08 \\
nplanning-sat-2 \silvermedal & 2.96 & 16.46 & 9.81 & 5.74 & 5.00 & 2.00 & 16.81 & 17.98 & 5.66 & 10.95 & 9.91 & 0.97 & 6.40 & 110.65 \\
\rowcolor{red!10} \textcolor{red}{\enhsptwentyfive-anytime} & 1.96 & 11.21 & 8.30 & 15.38 & \textbf{10.14} & 3.04 & 15.69 & 6.98 & 4.05 & 11.67 & 7.40 & 2.47 & 7.29 & 105.59 \\
TamerLite-sat-2 \bronzemedal & 4.74 & 12.61 & 11.59 & 13.00 & 5.00 & 2.96 & 0.00 & 17.52 & 7.00 & 0.90 & 5.92 & 0.00 & 12.43 & 93.66 \\
Tyr-sat-ground & \textbf{7.32} & \textbf{17.76} & 13.28 & 2.00 & 2.00 & 0.88 & 14.62 & 7.93 & 3.76 & 0.00 & \textbf{14.74} & 0.00 & 0.00 & 84.28 \\
nplanning-sat-1 & 0.68 & 10.94 & 8.23 & 5.77 & 3.20 & 2.00 & 17.04 & 1.61 & 5.70 & 10.48 & 9.98 & 0.97 & 6.40 & 83.01 \\
\bottomrule
\end{tabular}
\end{NumericTableBox}
\caption{Satisficing SNP+LNP: per-domain and total IPC scores. ENHSP baselines are shaded.}
\label{tab:overall-sat}
\end{table}

\paragraph{Optimal SNP+LNP Subtrack}

The Optimal SNP+LNP subtrack, scored by coverage, is reported in \Cref{tab:overall-opt}.
Only one team entered this subtrack, with two Tyr planners.
Tyr-opt-ground solves $83/260$ tasks, compared with $71/260$ for Tyr-opt-lift.
\texttt{settlers-snp} is not solved by any Optimal planner.
On \texttt{gear-car}, both Tyr variants solve no instances, while the $\hblindheuristic$ A$^\ast$ baseline solves $10$ problems. 
The logs show that Tyr-opt-ground mostly hits the memory limit, while Tyr-opt-lift times out without producing a plan.
The small number of entries and the low coverage show how difficult it remains to prove optimality on the benchmark considered here, with its full numeric expressivity.

\begin{table}[htbp]
\NumericTableSetup
\begin{NumericTableBox}
\rowcolors{3}{gray!10}{white}
\begin{tabular}{lrrrrrrrrrrrrr|r}
\toprule
Planner & \rotatebox{90}{\texttt{expedition}} & \rotatebox{90}{\texttt{forestfire}} & \rotatebox{90}{\texttt{line-ex.-snp}} & \rotatebox{90}{\texttt{onlycraft-opt}} & \rotatebox{90}{\texttt{petri-net}} & \rotatebox{90}{\texttt{settlers-snp}} & \rotatebox{90}{\texttt{2048}} & \rotatebox{90}{\texttt{coins}} & \rotatebox{90}{\texttt{factory-robot}} & \rotatebox{90}{\texttt{gear-car}} & \rotatebox{90}{\texttt{rainbowttles-opt}} & \rotatebox{90}{\texttt{sailing-wind-opt}} & \rotatebox{90}{\texttt{ztalloc-sum}} & $\Sigma$ \\
\midrule
Tyr-opt-ground & \textbf{6} & \textbf{9} & \textbf{6} & \textbf{2} & \textbf{3} & 0 & \textbf{20} & \textbf{7} & \textbf{2} & 0 & \textbf{10} & \textbf{10} & \textbf{8} & 83 \\
\rowcolor{red!10} \textcolor{red}{$A^\star(\hblindheuristic)$} & 5 & 7 & 3 & \textbf{2} & 2 & 0 & \textbf{20} & 6 & 0 & \textbf{10} & 6 & 8 & 5 & 74 \\
Tyr-opt-lift & 5 & 6 & 4 & \textbf{2} & \textbf{3} & 0 & \textbf{20} & 6 & 0 & 0 & \textbf{10} & 9 & 6 & 71 \\
\bottomrule
\end{tabular}
\end{NumericTableBox}
\caption{Optimal SNP+LNP: per-domain and total coverage. The A$^\ast$ baseline is shaded.}
\label{tab:overall-opt}
\end{table}

\subsubsection{SNP Results}\label{sec:snp}

\paragraph{Agile SNP Subtrack}

\begin{figure}[t]
  \centering
  \includegraphics[width=\linewidth]{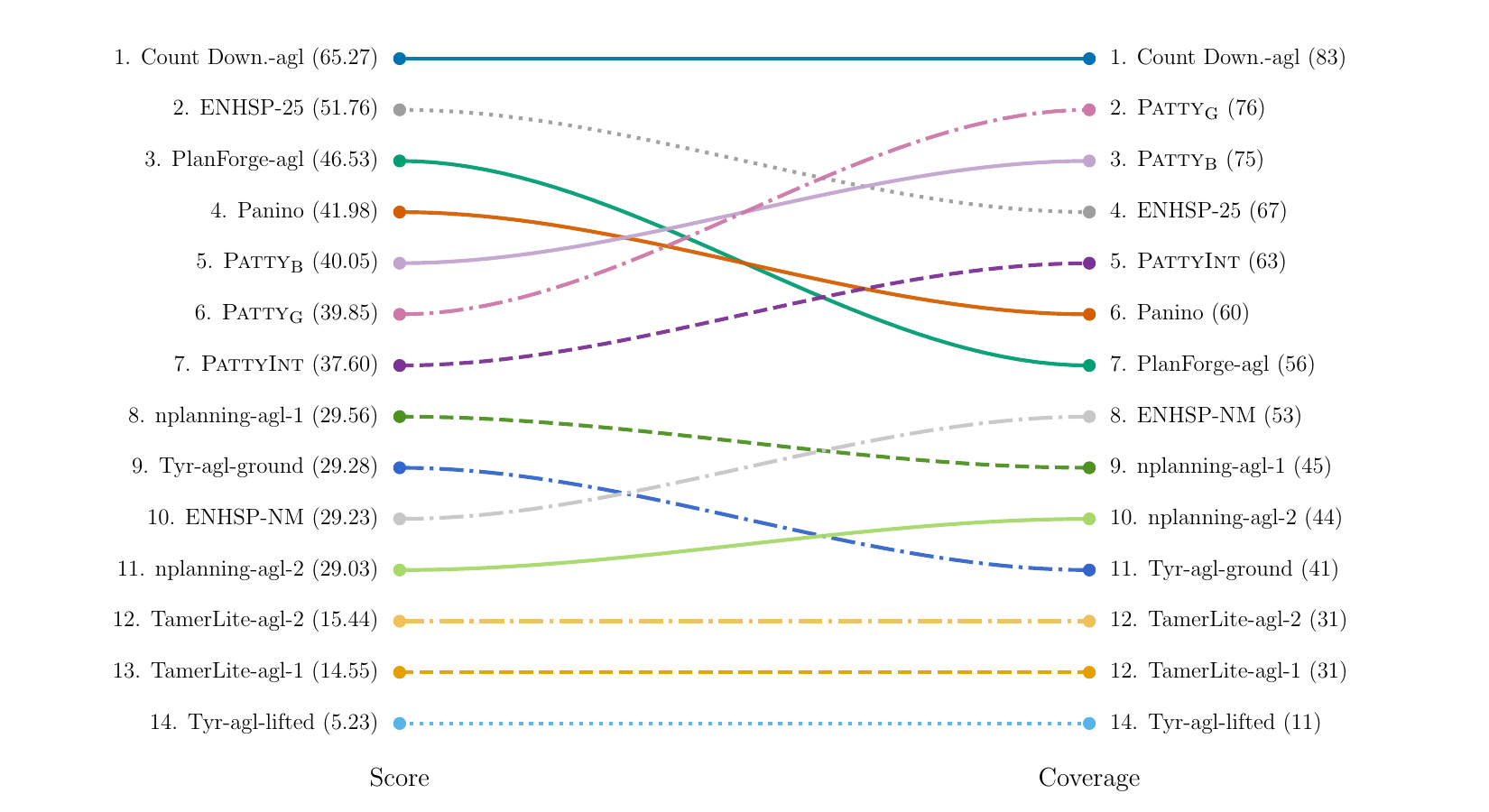}
  \caption{Agile SNP: ranking comparison between IPC score and coverage.}
  \label{fig:snp-agile-rank-comparison}
\end{figure}

\Cref{tab:snp-agile} reports the Agile SNP scores over the six SNP domains.
\textbf{Count Down.-agl} obtains the highest score by a clear margin, with $65.27/120$, followed by PlanForge-agl ($46.53$) and Panino ($41.98$), and also has the largest coverage, solving $83/120$ instances.
Count Down.-agl is also faster than the \enhsptwentyfive\ baseline on $51$ of their $65$ shared instances. 
The runner-up, PlanForge-agl, is faster than Count Down.-agl on $43$ of their $56$ shared instances, but Count Down.-agl solves $27$ additional instances and remains first overall.
Panino solves slightly more instances than PlanForge-agl ($60$ versus $56$), while PlanForge-agl is faster on $28$ of their $36$ shared instances.
The \textsc{Patty} planners obtain good coverage results, ranking just behind Count Down.-agl by coverage, but they rank lower by IPC score because several other planners solve the shared instances faster.
\textsc{PattyInt} solves fewer instances ($63$), but is faster than $\textsc{Patty}_{\textsc{b}}$ on $41$ of their $56$ shared instances and faster than $\textsc{Patty}_{\textsc{g}}$ on $42$ of $58$.
At domain level, Count Down.-agl obtains the best scores on \texttt{onlycraft-sat}, \texttt{petri-net}, and \texttt{settlers-snp}.
PlanForge-agl has the best score on \texttt{forestfire}, where it solves all instances and is faster than Count Down.-agl on $19$ of $20$ shared instances, while Tyr-agl-ground retains the best score on \texttt{expedition}, as in the Agile SNP+LNP subtrack.
\Cref{fig:snp-agile-rank-comparison} shows the relation between coverage and IPC score.

\begin{figure}[!htbp]
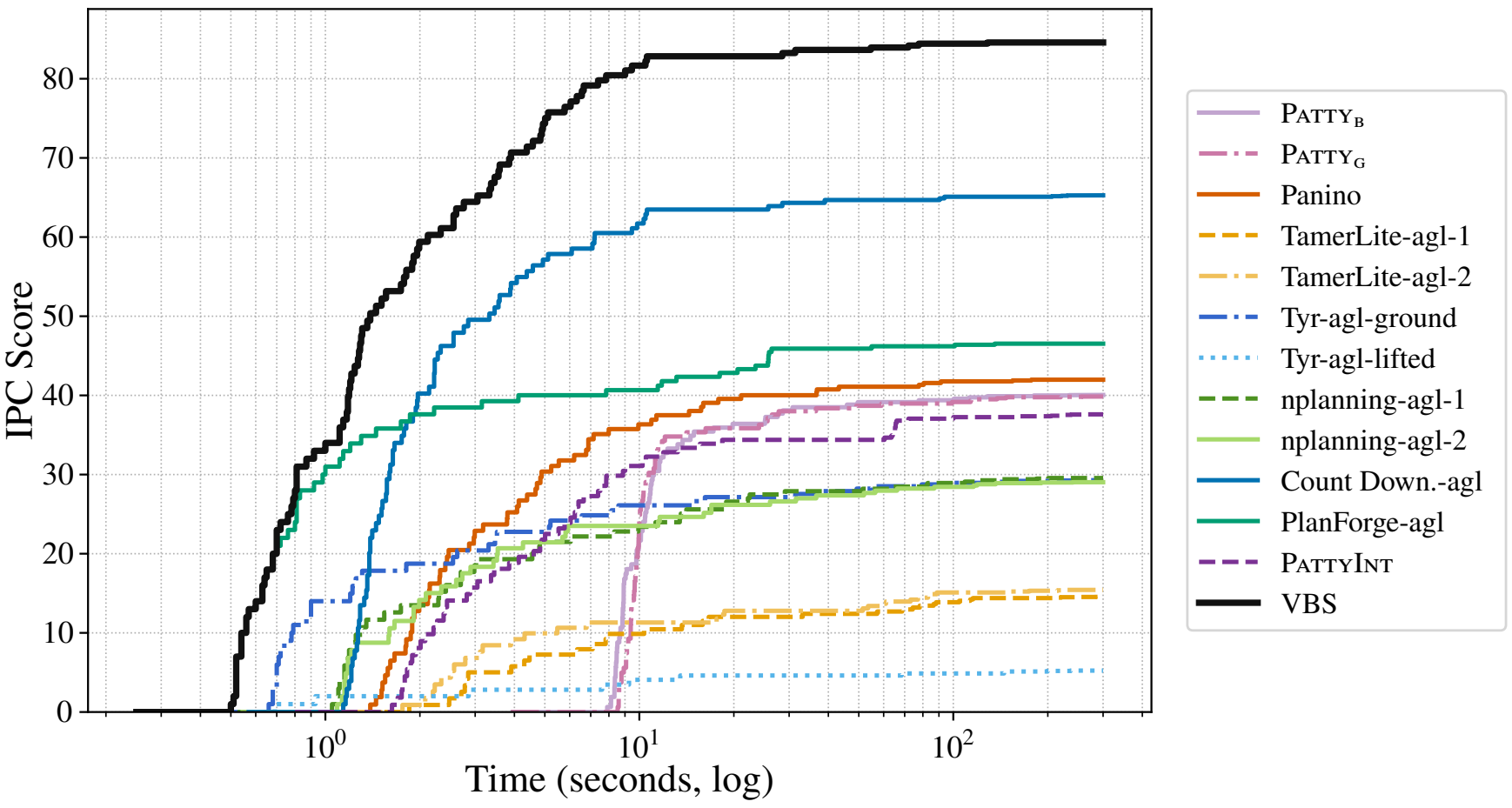

    \centering
    \resizebox{\linewidth}{!}{\begingroup \makeatletter 
\makeatother \endgroup  }
    \caption{Agile SNP: IPC score over time, including the VBS.}
    \label{fig:IPCoverTime_AGILE_SNP}
\end{figure}

\Cref{fig:IPCoverTime_AGILE_SNP} reports IPC score over time for the Agile SNP subtrack, including the VBS.
The VBS reaches $84.58$, about $30\%$ above Count Downward-agl ($65.27$).

\begin{table}[htbp]
\NumericTableSetup
\begin{NumericTableBox}
\rowcolors{2}{gray!10}{white}
\begin{tabular}{lrrrrrr|r}
\toprule
Planner & \rotatebox{90}{\texttt{expedition}} & \rotatebox{90}{\texttt{forestfire}} & \rotatebox{90}{\texttt{line-ex.-snp}} & \rotatebox{90}{\texttt{onlycraft-sat}} & \rotatebox{90}{\texttt{petri-net}} & \rotatebox{90}{\texttt{settlers-snp}} & $\Sigma$ \\
\midrule
Count Down.-agl \goldmedal & 2.20 & 17.71 & 4.13 & \textbf{14.63} & \textbf{17.18} & \textbf{9.41} & 65.27 \\
\rowcolor{red!10} \textcolor{red}{\enhsptwentyfive} & 0.97 & 16.34 & 7.16 & 13.50 & 10.91 & 2.88 & 51.76 \\
PlanForge-agl \silvermedal & 2.41 & \textbf{19.35} & 5.93 & 2.57 & 15.28 & 1.00 & 46.53 \\
Panino \bronzemedal & 1.27 & 15.60 & 7.11 & 11.94 & 3.45 & 2.62 & 41.98 \\
$\textsc{Patty}_{\textsc{b}}$ & 1.60 & 3.68 & 11.68 & 7.64 & 12.45 & 3.00 & 40.05 \\
$\textsc{Patty}_{\textsc{g}}$ & 1.01 & 4.20 & 11.95 & 8.10 & 12.15 & 2.45 & 39.85 \\
\textsc{PattyInt} & 1.81 & 5.22 & \textbf{14.73} & 13.48 & 2.36 & 0.00 & 37.60 \\
nplanning-agl-1 & 2.37 & 12.95 & 6.77 & 3.14 & 3.60 & 0.72 & 29.56 \\
Tyr-agl-ground & \textbf{5.54} & 14.86 & 6.94 & 1.71 & 0.09 & 0.14 & 29.28 \\
\rowcolor{blue!10} \textcolor{blue}{\enhspSOCS} & 2.44 & 12.34 & 8.53 & 5.54 & 0.00 & 0.38 & 29.23 \\
nplanning-agl-2 & 2.31 & 13.89 & 6.90 & 2.72 & 3.03 & 0.18 & 29.03 \\
TamerLite-agl-2 & 2.74 & 5.81 & 3.63 & 2.14 & 0.00 & 1.11 & 15.44 \\
TamerLite-agl-1 & 1.46 & 0.55 & 4.35 & 7.00 & 0.03 & 1.16 & 14.55 \\
Tyr-agl-lifted & 0.04 & 0.39 & 2.99 & 1.00 & 0.00 & 0.82 & 5.23 \\
\bottomrule
\end{tabular}
\end{NumericTableBox}
\caption{Agile SNP: per-domain and total IPC scores. ENHSP baselines are shaded.}
\label{tab:snp-agile}
\end{table}

\paragraph{Satisficing SNP Subtrack}

\begin{figure}[t]
  \centering
  \includegraphics[width=\linewidth]{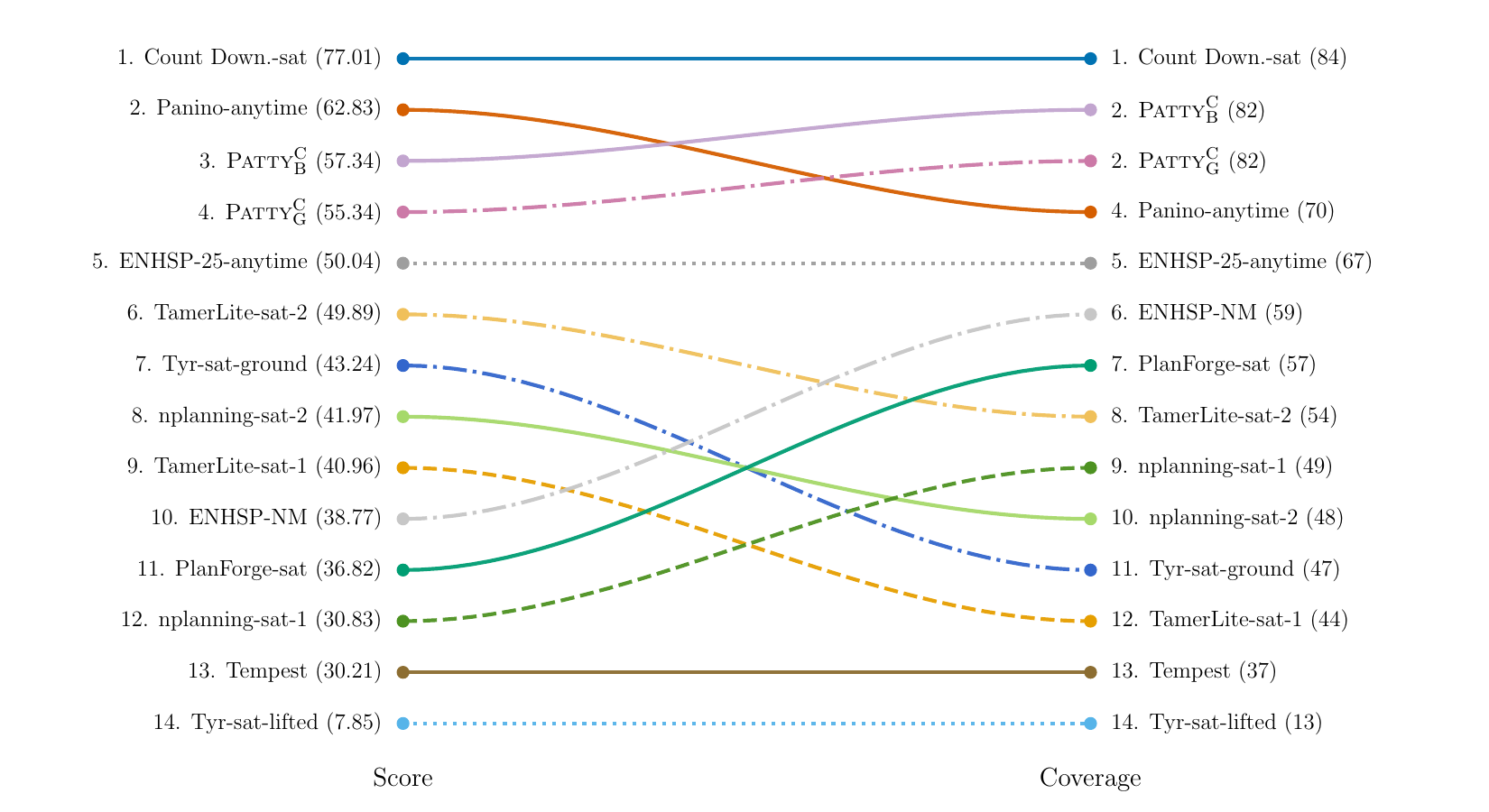}
  \caption{Satisficing SNP: ranking comparison between IPC score and coverage.}
  \label{fig:snp-sat-rank-comparison}
\end{figure}

\Cref{tab:snp-sat} reports the Satisficing SNP scores over the same six domains.
\textbf{Count Down.-sat} obtains the highest score, with $77.01/120$, followed by Panino-anytime ($62.83$) and $\textsc{Patty}_{\textsc{b}}^{\textsc{c}}$ ($57.34$).
The longer cutoff has only a small effect on total coverage: the union of solved SNP instances is $103/120$, compared with $99$ in Agile.
Count Down.-sat is also first by coverage, with $84$ solved instances. With the longer cutoff, the two \textsc{Patty} planners also increase their coverage, solving $82$ instances each.
\Cref{fig:snp-sat-rank-comparison} reports the corresponding score-coverage ranking.
Panino-anytime solves fewer instances than the two \textsc{Patty} planners, but ranks second by IPC score. Its score comes from the best result on \texttt{onlycraft-sat} and lower-cost plans on many shared instances.
Count Down.-sat obtains strong scores on \texttt{petri-net} and \texttt{settlers-snp}, supporting its margin over the other planners.
$\textsc{Patty}_{\textsc{b}}^{\textsc{c}}$ ranks third with high coverage. Tyr-sat-ground covers fewer instances overall, but obtains the best scores on \texttt{expedition} and \texttt{forestfire}: on the former it has the highest coverage, while on the latter the difference is due to lower plan costs.

We report only the final VBS score, obtained by selecting the lowest-cost plan per instance.
The VBS reaches $102.74$, about $33\%$ above Count Downward-sat.

\begin{table}[htbp]
\NumericTableSetup
\begin{NumericTableBox}
\rowcolors{2}{gray!10}{white}
\begin{tabular}{lrrrrrr|r}
\toprule
Planner & \rotatebox{90}{\texttt{expedition}} & \rotatebox{90}{\texttt{forestfire}} & \rotatebox{90}{\texttt{line-ex.-snp}} & \rotatebox{90}{\texttt{onlycraft-sat}} & \rotatebox{90}{\texttt{petri-net}} & \rotatebox{90}{\texttt{settlers-snp}} & $\Sigma$ \\
\midrule
Count Down.-sat \goldmedal & 3.33 & 16.01 & 9.65 & 15.22 & \textbf{19.89} & \textbf{12.89} & 77.01 \\
Panino-anytime \silvermedal & 2.16 & 15.95 & 13.87 & \textbf{18.45} & 3.70 & 8.70 & 62.83 \\
$\textsc{Patty}_{\textsc{b}}^{\textsc{c}}$ \bronzemedal & 3.82 & 9.05 & \textbf{20.00} & 10.47 & 7.79 & 6.22 & 57.34 \\
$\textsc{Patty}_{\textsc{g}}^{\textsc{c}}$ & 1.82 & 10.23 & 18.80 & 12.81 & 7.38 & 4.30 & 55.34 \\
\rowcolor{red!10} \textcolor{red}{\enhsptwentyfive-anytime} & 1.96 & 11.21 & 8.30 & 15.38 & 10.14 & 3.04 & 50.04 \\
TamerLite-sat-2 & 4.74 & 12.61 & 11.59 & 13.00 & 5.00 & 2.96 & 49.89 \\
Tyr-sat-ground & \textbf{7.32} & \textbf{17.76} & 13.28 & 2.00 & 2.00 & 0.88 & 43.24 \\
nplanning-sat-2 & 2.96 & 16.46 & 9.81 & 5.74 & 5.00 & 2.00 & 41.97 \\
TamerLite-sat-1 & 4.76 & 11.64 & 11.60 & 4.00 & 5.00 & 3.96 & 40.96 \\
\rowcolor{blue!10} \textcolor{blue}{\enhspSOCS} & 2.84 & 11.00 & 12.70 & 11.26 & 0.00 & 0.97 & 38.77 \\
PlanForge-sat & 1.34 & 10.32 & 5.13 & 2.67 & 16.36 & 1.00 & 36.82 \\
nplanning-sat-1 & 0.68 & 10.94 & 8.23 & 5.77 & 3.20 & 2.00 & 30.83 \\
Tempest & 5.00 & 1.47 & 4.08 & 1.83 & 16.82 & 1.00 & 30.21 \\
Tyr-sat-lifted & 0.73 & 0.99 & 3.54 & 0.83 & 0.75 & 1.00 & 7.85 \\
\bottomrule
\end{tabular}
\end{NumericTableBox}
\caption{Satisficing SNP: per-domain and total IPC scores. ENHSP baselines are shaded.}
\label{tab:snp-sat}
\end{table}

\Cref{tab:snp-opt} reports the Optimal SNP coverage results, with planners ordered by decreasing coverage.
\textbf{Count Down. Tog.-opt-2}
obtains the highest coverage, solving $45/120$ tasks.
Count Down. Tog.-opt-1 and PlanForge-opt-2 tie for second place with $35$ solved tasks, followed by Count Down.-opt-1 with $34$.
The gap is mainly due to \texttt{petri-net} and \texttt{onlycraft-opt}. Count Down. Tog.-opt-2 solves $15$ and $6$ tasks on these two domains, compared with $9$ and $2$ for Count Down. Tog.-opt-1, and $10$ and $3$ for PlanForge-opt-2.
At domain level, \texttt{settlers-snp} remains unsolved by all Optimal planners. Several planners reach the same coverage on \texttt{expedition}, \texttt{forestfire}, and \texttt{line-exchange-snp}; among these ties, PlanForge-opt-2 reaches the tied coverage fastest on \texttt{expedition} and \texttt{forestfire}, while Count Down.-opt-1 does so on \texttt{line-exchange-snp}.

\begin{figure}[!htbp]
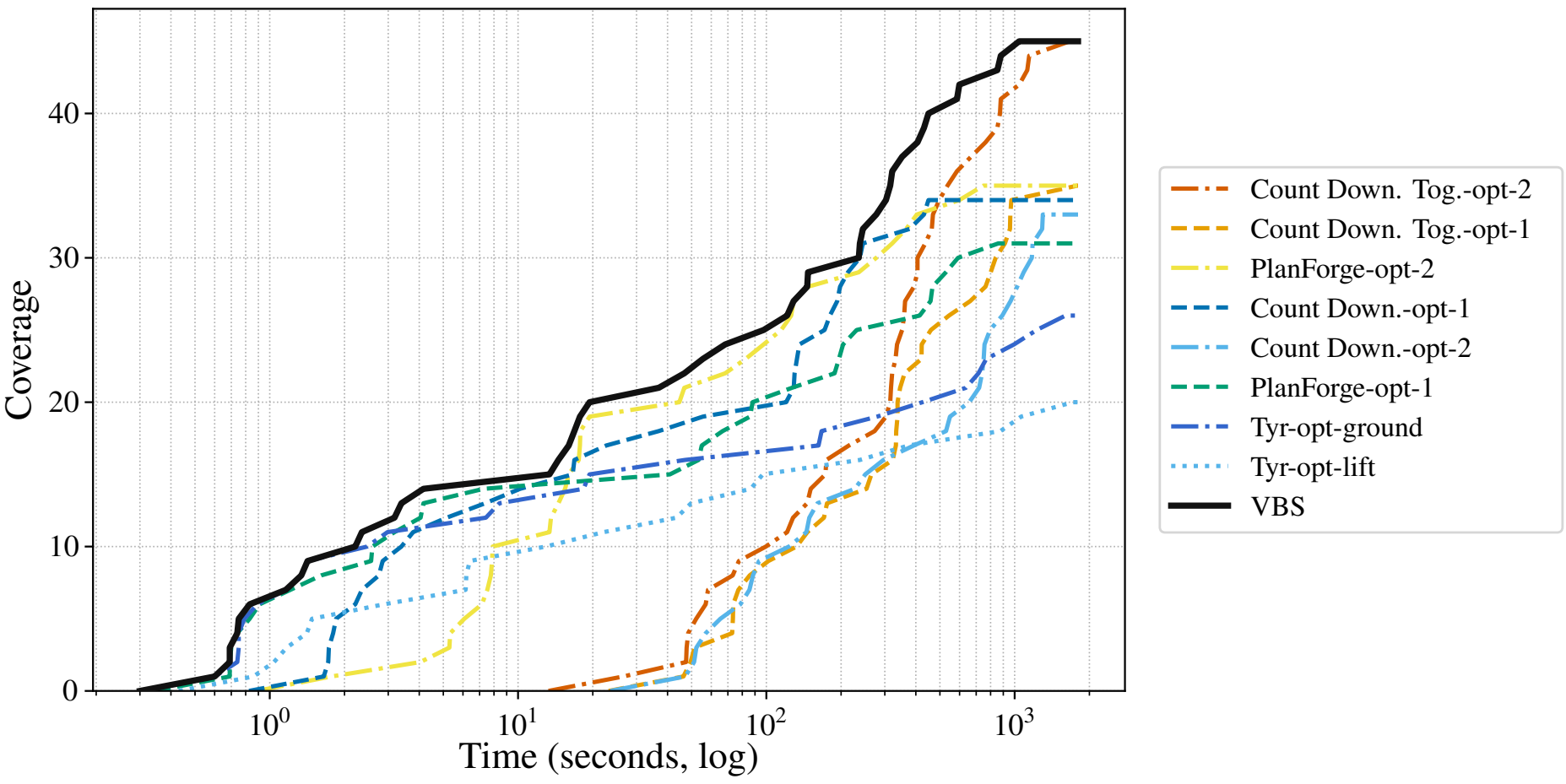

    \centering
    \resizebox{\linewidth}{!}{\begingroup \makeatletter %
\makeatother \endgroup  }
    \caption{Optimal SNP: coverage over time, including the VBS.}
    \label{fig:survival_OPTIMAL_SNP}
\end{figure}

\Cref{fig:survival_OPTIMAL_SNP} reports coverage over time for the Optimal SNP subtrack, with the VBS using the earliest solution time for each task.
Its final coverage is the same as that of Count Downward Together-opt-2 ($45$ tasks), but it reaches this coverage after $1043$ seconds instead of $1668$ seconds.
Count Downward Together-opt-1 and PlanForge-opt-2 both solve $35$ tasks, but PlanForge-opt-2 reaches this coverage after $748.38$ seconds, compared with $1788.46$ seconds for Count Downward Together-opt-1, and is faster on all $32$ tasks solved by both planners.

\begin{table}[htbp]
\NumericTableSetup
\begin{NumericTableBox}
\rowcolors{2}{gray!10}{white}
\begin{tabular}{lrrrrrr|r}
\toprule
Planner & \rotatebox{90}{\texttt{expedition}} & \rotatebox{90}{\texttt{forestfire}} & \rotatebox{90}{\texttt{line-ex.-snp}} & \rotatebox{90}{\texttt{onlycraft-opt}} & \rotatebox{90}{\texttt{petri-net}} & \rotatebox{90}{\texttt{settlers-snp}} & $\Sigma$ \\
\midrule
Count Down. Tog.-opt-2 \goldmedal & \textbf{6} & \textbf{11} & \textbf{7} & \textbf{6} & \textbf{15} & 0 & 45 \\
Count Down. Tog.-opt-1 \silvermedal & \textbf{6} & \textbf{11} & \textbf{7} & 2 & 9 & 0 & 35 \\
PlanForge-opt-2 \silvermedal & \textbf{6} & \textbf{11} & 5 & 3 & 10 & 0 & 35 \\
Count Down.-opt-1 \bronzemedal & \textbf{6} & 10 & \textbf{7} & 2 & 9 & 0 & 34 \\
Count Down.-opt-2 & \textbf{6} & \textbf{11} & 5 & 2 & 9 & 0 & 33 \\
PlanForge-opt-1 & 5 & \textbf{11} & 4 & 2 & 9 & 0 & 31 \\
\rowcolor{red!10} \textcolor{red}{$A^\star(\hmaxheuristic)$} & 5 & \textbf{11} & 5 & 2 & 3 & 0 & 26 \\
Tyr-opt-ground & \textbf{6} & 9 & 6 & 2 & 3 & 0 & 26 \\
Tyr-opt-lift & 5 & 6 & 4 & 2 & 3 & 0 & 20 \\
\rowcolor{red!10} \textcolor{red}{$A^\star(\hblindheuristic)$} & 5 & 7 & 3 & 2 & 2 & 0 & 19 \\
\bottomrule
\end{tabular}
\end{NumericTableBox}
\caption{Optimal SNP: per-domain and total coverage. A$^\ast$ baselines are shaded.}
\label{tab:snp-opt}
\end{table}

\clearpage
\subsection{Conclusions}
\label{sec:conclusions}

The 2026 edition records a clear increase in interest in numeric planning, with participation rising from two teams in IPC-2023 to ten in IPC-2026.
The Agile and Satisficing subtracks received most of the entries.
The large number of entries in Optimal SNP also reflects the growing body of recent work on cost-optimal SNP~\cite{gnad2025pdbs,fritzsche2026managing,fritzsche2026domain,SchindlerSpeckHelmert2026}.

Novelty-based search appears in several of the strongest entries: Panino won the Agile Overall and Satisficing Overall subtracks, nplanning ranked second in both, and Panino also placed among the top three in the corresponding SNP subtracks.
The competition also shows renewed interest in planning as satisfiability for numeric planning, represented by \textsc{Patty}~\cite{DBLP:journals/ai/CardelliniGM26} and its integer extension \textsc{PattyInt}~\cite{TEAM9_PATTINT}.

Support remains more limited for the Optimal Overall subtrack, which requires support for the more expressive Linear Numeric Planning (LNP) fragment.
This leaves optimal LNP as an open direction for numeric planning research.
For future editions, we are interested in broadening the range of supported features, including conditional effects~\cite{DBLP:conf/ecai/BonassiAPS25} and state-dependent action costs~\cite{Leofante2023}.

\section*{Acknowledgements}

We thank all participants and benchmark contributors.
In particular, for the Epistemic Track we thank Ngoc La Dutta from MIT for contributing with the \sr\ domain, and Ganesh Perumal for \cs.
For the Numeric Track, we thank Christian Muise and the Mu Lab at Queen's University for contributing three domains: \texttt{2048}, by Christian Muise, Samantha Papais, and Ronny Rochwerg; \texttt{coins}, by Connor Little; and \texttt{ztalloc}, by Christian Muise, which forms the basis of \texttt{ztalloc-sum}.
We thank Alba Gragera Alvarez from Universidad Carlos III de Madrid for contributing \texttt{rainbowttles}.
We also thank Yarin Benyamin and colleagues for the Minecraft domain that inspired \texttt{onlycraft}, and Carl Hentges for co-developing \texttt{sailing-wind}.
We also thank the Department of Engineering Science at the University of Oxford for
providing the computational resources used to run the competition. Luigi Bonassi was supported by the joint UKRI and AISI-DSIT Systemic Safety Grant [grant number UKRI854].
Francesco Fabiano has been supported by EPSRC grant EP/Y028872/1, Mathematical Foundations of Intelligence: An ``Erlangen Programme'' for AI.
Francesco Percassi was supported by a UKRI Future Leaders Fellowship [grant number MR/Z00005X/1].

\clearpage

\bibliographystyle{apalike}
\bibliography{references}

\end{document}